\PassOptionsToPackage{table}{xcolor}
\documentclass[10pt,twocolumn,letterpaper]{article}
\usepackage[pagenumbers]{cvpr}      

\usepackage{multirow}
\usepackage{booktabs}
\usepackage{float}
\usepackage{xcolor}
\usepackage{amsmath,amssymb}
\usepackage{algorithm} 
\usepackage{algpseudocode}

\definecolor{cvprblue}{rgb}{0.21,0.49,0.74}
\usepackage[pagebackref,breaklinks,colorlinks,allcolors=cvprblue]{hyperref}
\makeatletter
\providecommand{\theHALG@line}{}
\renewcommand{\theHALG@line}{\thealgorithm.\arabic{ALG@line}}
\makeatother

\def\confName{CVPR}
\def\confYear{2027}

\title{Improving Adversarial Transferability in Vision-Language Models through Controlled Deformation}

\author{
Chong-zhi Gao \quad Wenhui Kong \quad Ligang Zheng\\
Guangzhou University\\
{\tt\small czgao@gzhu.edu.cn, 
2112506068@e.gzhu.edu.cn, 
zlg@gzhu.edu.cn}
}

\begin{document}
\maketitle
\begin{abstract}
	Input deformation can improve adversarial transferability across vision--language models, yet its intensity introduces two competing effects: the agreement between surrogate and target models, and the strength of the attack itself. We observe that stronger deformation reduces the discrepancy between the surrogate and target adversarial margins---the gaps between matched and mismatched similarities---while shrinking the surrogate margin, with transferability peaking at moderate intensity. We explain this behavior with a low-discrepancy, high-margin (LDHM) sufficient condition: a top-1 retrieval error is guaranteed to transfer once the surrogate adversarial margin exceeds its absolute discrepancy from the target margin. Motivated by this trade-off, we propose Intensity-Controlled Local Affine Warping (ICLAW), which smoothly superposes random local affine motions and rescales the resulting displacement field to a prescribed root-mean-square magnitude. Combining ICLAW with trajectory mixing and alternating contrastive optimization yields our full attack, ICLA-CA. Across heterogeneous architectures, ICLA-CA substantially improves black-box attack success rates for image--text retrieval, and the same perturbations transfer to downstream tasks such as image captioning and visual grounding, as well as to large vision--language models. Used as a drop-in replacement for the input transformations of existing attacks, ICLAW also consistently improves their transferability. The GitHub repository is available at: \url{https://github.com/liky21/ICLA-CA}
\end{abstract}
\section{Introduction}
\label{sec:introduction}

Transfer-based adversarial attacks evaluate the robustness of vision--language pre-training (VLP) models by generating adversarial examples on an accessible surrogate and testing them on unseen target models. For image--text retrieval,
these attacks seek to make a model rank an incorrect image or caption above the correct match.  
\begin{figure}[H]
	\centering
	\includegraphics[width=0.99\columnwidth]{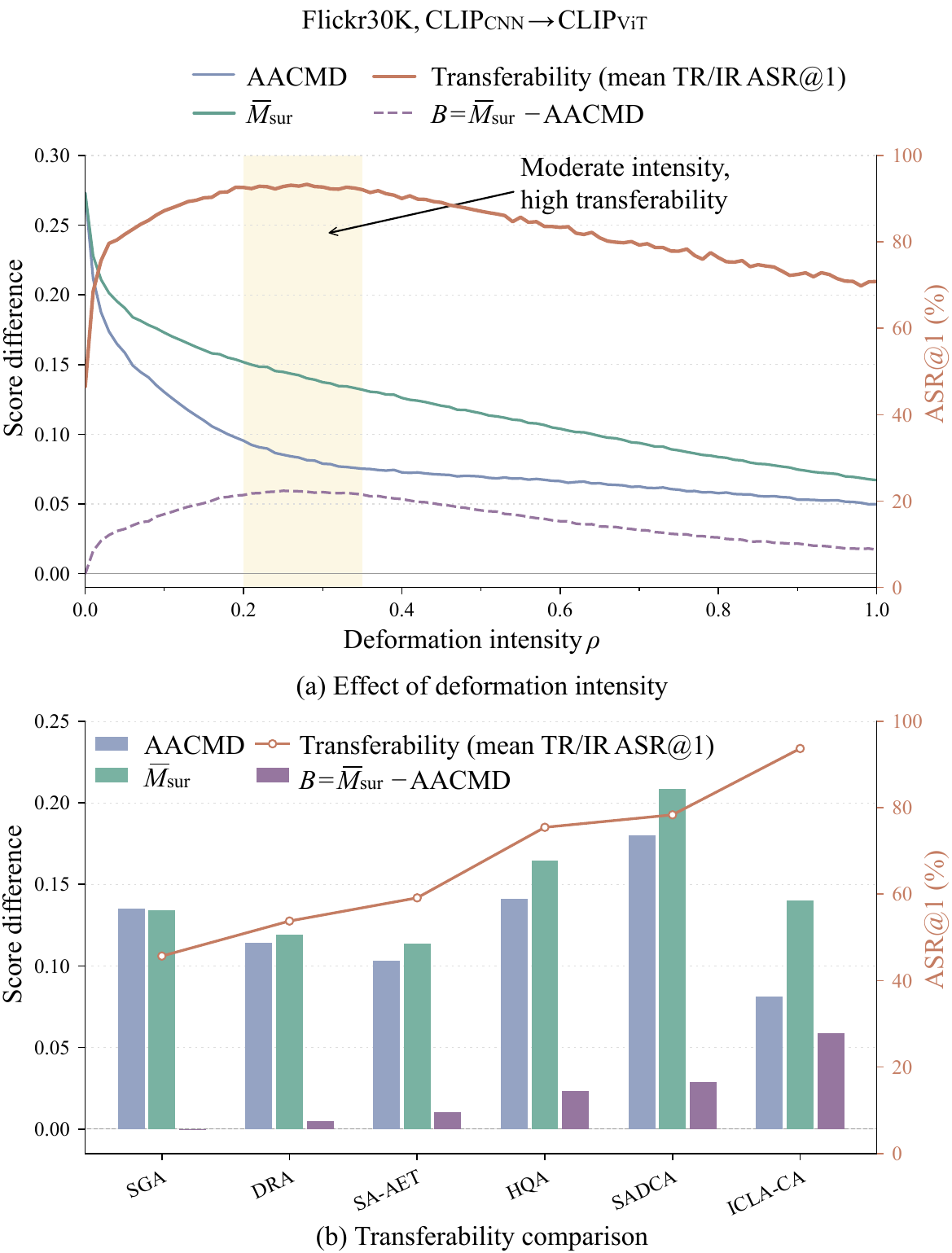}
	\caption{Balancing cross-model discrepancy and surrogate margin for transferable attacks. (a) Increasing deformation intensity reduces cross-model margin discrepancy but also weakens the surrogate margin. A moderate intensity range yields a favorable target margin bound $B$ and high transferability. (b) Incorporating our proposed deformation (ICLAW) into a contrastive attack framework achieves the largest $B$ and highest transferability among the compared attacks, despite not having the largest surrogate margin. These observations illustrate the LDHM intuition detailed in Section \ref{sec:ldhm_transferability}. Here,  $\overline M_{\mathrm{sur}}$ denotes the average surrogate margin; AACMD denotes the average absolute cross-model margin discrepancy, and $B=\overline M_{\mathrm{sur}}-\operatorname{AACMD}$ lower-bounds the average target margin. Transferability is measured by the mean ASR@1 across text and image retrieval.}
	\label{LDHM}
\end{figure}
Their effectiveness depends on whether an incorrect ranking produced on the surrogate is preserved on the target model, despite differences in its representations and scoring mechanism. Understanding this process is essential for exposing vulnerabilities shared across heterogeneous VLP architectures.

Existing methods ~\cite{LWWG23,GJRT24,JGGQ25,SADCA} improve transferability by diversifying the inputs used to compute attack gradients and leveraging cross-modal correspondences. Image deformation offers another way to diversify attack views, as in DeCoWA~\cite{DeCoWA} and EDA~\cite{EDA}. While these methods tune warping intensity to preserve semantics, the effect of varying deformation intensity on retrieval attacks remains unexplored. These advances motivate a more specific question for retrieval: how does deformation intensity affect both cross-model score agreement and the strength of the incorrect ranking produced by an attack?

We investigate this question by varying deformation intensity and observe a mismatch between margin agreement and transferability (Fig.~\ref{LDHM}(a)). As deformation intensity increases, the average absolute cross-model margin discrepancy (AACMD), which quantifies the disagreement between the surrogate and target models' adversarial retrieval margins, continues to decrease. Transferability, however, first improves, peaks at moderate intensity, and then declines. Thus, bringing the models' margins closer does not consistently improve transfer. This observation raises a question: why does transferability deteriorate while the discrepancy continues to shrink?

Closer inspection suggests that binary surrogate success hides an important loss of attack strength. Among high-intensity examples that fool the surrogate but fail on the target, we observe smaller surrogate adversarial margins than in the moderate-intensity setting. An incorrect candidate can still rank first on the surrogate, yet exceed the correct candidate by only a small amount. The remaining cross-model score differences can then reverse this ordering. These observations suggest that deformation has two competing effects: it can improve cross-model margin agreement while weakening the surrogate margin that supports an incorrect ranking. The benefit of moderate deformation thus reflects a balance between reducing discrepancy and preserving a sufficiently large surrogate margin for the incorrect ranking to survive transfer.

We interpret this trade-off through the \textbf{low-discrepancy, high-margin (LDHM)} condition: an adversarial retrieval error transfers whenever the surrogate margin exceeds its discrepancy from the target margin. This motivates balancing discrepancy reduction against retained attack strength. Our intensity sweep supports this view: the corresponding lower bound on the average target margin peaks in approximately the same moderate-intensity region as transferability. Section~\ref{sec:ldhm_transferability} presents the analysis.

Guided by this principle, we introduce \textbf{Intensity-Controlled Local Affine Warping (ICLAW)}. ICLAW blends randomly sampled local affine motions using smooth spatial weights, then rescales the resulting displacement field to a prescribed root-mean-square magnitude. This separates the sampled deformation pattern from its overall intensity, providing direct control over the geometric variation used during attack optimization. By integrating ICLAW into SADCA's positive--negative contrastive framework~\cite{SADCA} and retaining mixing within trajectory triangles as introduced in DRA~\cite{GJRT24}, we develop the \textbf{Intensity-Controlled Local Affine Contrastive Attack} (ICLA-CA). Warped auxiliary views provide gradient estimates under diverse spatial transformations for updating the adversarial image, encouraging perturbations that transfer across models. Compared with baseline attacks, ICLA-CA achieves a more favorable balance between surrogate adversarial margin and cross-model margin discrepancy, together with higher transferability (Fig.~\ref{LDHM}(b)).

Further experiments demonstrate transferability gains across heterogeneous VLP architectures and tasks, with the ICLAW intensity chosen using one reference configuration on Flickr30K and fixed thereafter. Ablations demonstrate the contributions of the method's components, while the intensity study supports the proposed margin--discrepancy trade-off.

Our main contributions are threefold:
\begin{itemize}
	\item We identify an empirical tradeoff in deformation-based attacks: stronger deformation reduces cross-model margin discrepancy while weakening surrogate adversarial margins, with transferability peaking at moderate intensity.
	\item We formulate the LDHM sufficient condition to interpret this tradeoff, connecting the observed transfer behavior to both cross-model margin agreement and incorrect-ranking strength.
	\item We introduce ICLAW, which combines smoothly weighted local affine motions with explicit control of displacement magnitude, and integrate it into our full attack ICLA-CA. The resulting attack achieves substantial transferability gains over existing baselines on image--text retrieval benchmarks. Replacing the original deformation modules in baseline attacks with ICLAW also improves their transferability, demonstrating its applicability beyond ICLA-CA.
\end{itemize}
\section{Related Work}
\subsection{Transferable Attacks on VLP Models}

Transfer-based attacks on VLP models generate adversarial examples on an accessible surrogate and transfer them to unseen target models. Existing methods improve transferability through input diversification, trajectory-based sampling, and stronger cross-modal interactions.

SGA~\cite{LWWG23} constructs sets of image and text views to obtain cross-modal guidance beyond individual image--text pairs. DRA~\cite{GJRT24} diversifies attack inputs within intersection regions along the adversarial trajectory. SA-AET~\cite{JGGQ25} extends this approach by sampling within triangles formed by clean, historical, and current adversarial examples, while projecting features into a semantic corpus subspace to reduce irrelevant feature contributions. MFHA~\cite{CCOD25} combines structural and spectral image transformations with text augmentation and cross-modal contrastive constraints.

Complementing these diversification strategies, HQA-VLAttack~\cite{LLXX26} and SADCA~\cite{SADCA} explicitly exploit matched and mismatched image--text relations. HQA-VLAttack first generates adversarial texts and then optimizes images to decrease matched-pair similarity and increase mismatched-pair similarity. SADCA alternates image and text updates through positive--negative contrastive interactions and incorporates semantic augmentation to enrich attack views. Our framework builds on SADCA's contrastive optimization and the trajectory-region mixing used in DRA. Within this framework, we investigate how deformation intensity affects the strength of incorrect retrieval rankings and their preservation across models.


\subsection{Deformation-Based Attacks}
Deformation-based attacks diversify the spatial configurations used to estimate attack gradients. DeCoWA~\cite{DeCoWA} uses thin-plate-spline (TPS) warps, while EDA~\cite{EDA} extends TPS-based augmentation with flexible control-point layouts and appearance transformations. GLEAM~\cite{GLEAM} and LSSA~\cite{LSSA} improve transferability via global--local transformations and local shuffling with neighborhood sampling, respectively. Although these methods offer mechanisms for adjusting deformation strength, the resulting deformation magnitude is not explicitly calibrated across sampled transformations. Our proposed ICLAW enables direct and straightforward control of deformation intensity through a single parameter. It smoothly blends randomly sampled local affine motions and calibrates each resulting displacement field to a prescribed root-mean-square magnitude. This allows intensity to be adjusted on a consistent geometric scale across different deformation patterns. Within VLP retrieval attacks, we use this explicit control to investigate how deformation intensity affects both cross-model discrepancy and the surrogate adversarial retrieval margin.

\subsection{Theoretical Analyses of Adversarial Transferability}

Theoretical studies have examined how surrogate attack effectiveness and cross-model differences jointly affect transferability. TRS~\cite{TRS} derives transferability bounds involving gradient similarity and model smoothness. TPA~\cite{TPA} separates surrogate attack effectiveness from cross-model loss change and derives a bound on the latter, showing that greater flatness alone does not ensure better transferability. DRAP~\cite{DRAP} further analyzes target adversarial risk through surrogate risk, loss-landscape sharpness, and discrepancy between surrogate and target model distributions. Within VLP research, SA-AET~\cite{JGGQ25} analyzes interactions among perturbation components to explain the benefits of trajectory-based diversification.

These studies provide foundations for jointly considering attack strength and model discrepancy. We examine this relationship through retrieval rankings: whether an incorrect candidate selected on the surrogate retains its score advantage on the target. In the top-1 retrieval setting, our LDHM sufficient condition guarantees transfer when the surrogate adversarial margin exceeds its absolute cross-model discrepancy. This condition motivates our investigation of deformation intensity: stronger deformation may reduce cross-model margin discrepancy while also weakening the surrogate adversarial margin. We therefore study these effects jointly to guide intensity control in ICLAW.

%
%

\section{Construction}
\label{sec:construction}

\subsection{Framework overview}
\label{subsec:framework_overview}

ICLA-CA applies ICLAW to trajectory-mixed images to construct augmented views for adversarial image optimization. Given a clean image $v$ and its associated caption set $T$, we generate adversarial counterparts $(\tilde v,\tilde T)$ by alternating text and image updates on a surrogate model. The attack targets the ranking induced by the contrastive objective: it lowers the similarity between an image and its matched captions while raising that to mismatched captions, pushing matched captions below mismatched ones in retrieval.

During image optimization, trajectory mixing combines the clean image with the previous and current attack iterates. Our ICLAW then applies a smooth random deformation to each mixture, with the deformation intensity controlled by $\rho$. These image views, together with augmented caption sets, are used to evaluate the image contrastive objective. Gradients propagate through ICLAW and trajectory mixing to update the current adversarial image. Text generation uses word substitutions within the prescribed budget, while image updates are projected onto the allowed pixel-perturbation set. Section~\ref{sec:iclaw} defines ICLAW and its intensity control; Section~\ref{subsec:iclawa_generation} details augmented-view construction and the full alternating procedure.

\subsection{ICLAW deformation}
\label{sec:iclaw}

ICLAW generates spatially varying image deformations with a prescribed global intensity. It blends random local affine displacements into a smooth field and rescales this field before sampling the input image.

Let $I\in\mathbb{R}^{H\times W\times C}$ be an input image, where $H$, $W$, and $C$ denote its height, width, and number of channels. Let $\Omega\subset(-1,1)^2$ be its grid of normalized pixel centers, with the image center at $(0,0)$. To let the deformation vary across the image while keeping field construction inexpensive, we model it as a superposition of $K_{\mathrm{reg}}=3$ overlapping regions, each contributing an affine displacement centered at $q_j$ and attenuated by a Gaussian kernel. For each region $j$, we independently sample a center $q_j\in[-0.7,0.7]^2$, a matrix $A_j\in\mathbb{R}^{2\times2}$ with entries in $[-0.5,0.5]$, and a translation $\tau_j\in[-1,1]^2$. At location $p\in\Omega$, the local displacement and its Gaussian weight are
\begin{equation}
\label{eq:iclaw_local_fields}
\begin{aligned}
d_j(p)&=A_j(p-q_j)+\tau_j,\\
w_j(p)&=\exp\!\left(-\frac{\|p-q_j\|_2^2}{2\sigma^2}\right),
\end{aligned}
\end{equation}
where $\sigma>0$ controls the spatial extent of each region. Here, $A_j$ determines how the displacement varies around $q_j$, and $\tau_j$ supplies its translation component. We blend the local displacements as
\begin{equation}
\label{eq:iclaw_blended_field}
u(p)=\frac{\sum_{j=1}^{K_{\mathrm{reg}}}w_j(p)d_j(p)}
{1+\sum_{j=1}^{K_{\mathrm{reg}}}w_j(p)}.
\end{equation}
The constant $1$ represents a zero-displacement background, attenuating the unscaled field away from the sampled centers.

To control deformation intensity, we rescale the field using its root-mean-square (RMS) magnitude:
\begin{equation}
\label{eq:iclaw_intensity}
\begin{aligned}
r(u)&=\sqrt{\frac{1}{HW}\sum_{p\in\Omega}\|u(p)\|_2^2},\\
\widehat u(p)&=\frac{\rho}{\max(r(u),\varepsilon_{\mathrm{num}})}u(p),
\end{aligned}
\end{equation}
where $\rho\geq0$ is the target RMS displacement in normalized coordinates and $\varepsilon_{\mathrm{num}}=10^{-8}$ ensures numerical stability. When $r(u)\geq\varepsilon_{\mathrm{num}}$, the rescaled field satisfies $r(\widehat u)=\rho$. Applying the same scale factor at every location preserves the field's relative spatial structure.

Let $\xi=\{(q_j,A_j,\tau_j)\}_{j=1}^{K_{\mathrm{reg}}}$ collect the sampled deformation parameters. We define the ICLAW operation by bilinear backward sampling:
\begin{equation}
\label{eq:iclaw_operator}
\bigl[\mathcal W_{\mathrm{ICLAW}}(I;\xi,\rho)\bigr](p)
=\operatorname{Bilinear}\!\left(I,p+\widehat u(p)\right).
\end{equation}
Each output location $p$ thus samples the input image at $p+\widehat u(p)$, preserving the image dimensions. For fixed $\xi$ and $\rho$, this operation is differentiable with respect to the input image, allowing gradients to propagate during image optimization.

\subsection{Adversarial example generation}
\label{subsec:iclawa_generation}

\noindent\textbf{Contrastive objectives.}
Given the clean image and caption set $(v,T)$, our goal is to generate $(\tilde v,\tilde T)$. Let $B[v,\epsilon_v]$ denote the set of images with valid pixel values in $[0,1]$ and $L_\infty$ distance at most $\epsilon_v$ from $v$. The deformation intensity $\rho$ controls the optimization views, and $\epsilon_v$ constrains the adversarial image output.

We use $\operatorname{Cos}(x,t)$ for cosine similarity between the image and text embeddings produced by the surrogate model. When either argument is a collection, $\operatorname{Cos}$ averages over all image--caption pairs, treating an individual sample as a singleton. Following SADCA~\cite{SADCA}, we obtain a positive image $v_{\mathrm{pos}}$ by approximately maximizing $\operatorname{Cos}(x,T)$ over $x\in B[v,\epsilon_v]$.

For each adversarial caption $\tilde t\in\tilde T$ and the shared adversarial image $\tilde v$, we maximize
\begin{equation}
\label{eq:iclawa_contrastive_objectives}
\begin{aligned}
\mathcal L_t(\tilde t)
&=-\operatorname{Cos}(\tilde v,\tilde t)
  -\operatorname{Cos}(v_{\mathrm{pos}},\tilde t)\\
&\quad+\lambda_t\operatorname{Cos}(V_{\mathrm{neg}},\tilde t),\\
\mathcal L_v(\tilde v)
&=-\operatorname{Cos}(\tilde v,\tilde T)
  -\operatorname{Cos}(\tilde v,T)\\
&\quad+\lambda_v\operatorname{Cos}(\tilde v,T_{\mathrm{neg}}),
\end{aligned}
\end{equation}
where $V_{\mathrm{neg}}$ and $T_{\mathrm{neg}}$ contain mismatched images and captions, and $\lambda_t,\lambda_v>0$ are effective negative-sample weights. Thus, the text objective is evaluated per caption, while the image objective averages over the corresponding caption sets.

Starting from $\tilde v=v$ and $\tilde T=T$, we perform $N_{\mathrm{alt}}$ rounds, each consisting of a text stage followed by $N_{\mathrm{img}}$ image updates. Momentum is initialized to zero once and carried across rounds.

\noindent\textbf{Adversarial text generation.}
At each round, we restart from each original caption, rank its words by importance, and obtain candidate substitutions from a masked language model. We select admissible substitutions that maximize $\mathcal L_t$ under the word-substitution budget $\epsilon_t$ relative to the original caption, while holding the current adversarial image fixed. The resulting caption set $\tilde T$ remains fixed during the subsequent image stage.

\noindent\textbf{Augmented-view construction.}
At the start of each image stage, we initialize $\tilde v^0$ by adding uniform noise to the input image and clipping to $[0,1]$. Subsequent image updates are projected onto $B[v,\epsilon_v]$. Let $\tilde v^s$ and $\tilde v^{s-1}$ denote the current and previous images at step $s$. The anchor $\tilde v^{-1}$ for the first step is a clean image perturbed with uniform noise; it is sampled once per round and shared across all mixtures.

We construct $K_{\mathrm{mix}}$ image views through trajectory mixing followed by ICLAW:
\begin{equation}
\label{eq:iclawa_augmented_views}
\begin{aligned}
z_k^s
&=a_kv+b_k\tilde v^{s-1}+c_k\tilde v^s,
\qquad k=1,\ldots,K_{\mathrm{mix}},\\
\tilde V_{\mathrm{aug}}^s
&=\left\{
\mathcal W_{\mathrm{ICLAW}}(z_k^s;\xi_k^s,\rho)
\right\}_{k=1}^{K_{\mathrm{mix}}}.
\end{aligned}
\end{equation}
The random coefficients satisfy $a_k,b_k,c_k\geq0$ and $a_k+b_k+c_k=1$. They are sampled once per image stage and remain fixed within that stage. The ICLAW parameters $\xi_k^s$ are sampled independently for each view and step, using the operation defined in Section~\ref{sec:iclaw}.

At each image step, we also construct $T_{\mathrm{aug}}^s$ and $\tilde T_{\mathrm{aug}}^s$ by concatenating each caption with its partner in a random permutation of the corresponding caption set, $T$ or $\tilde T$; self-pairing is allowed. For image optimization, we replace $\tilde v$, $\tilde T$, and $T$ in $\mathcal L_v$ with $\tilde V_{\mathrm{aug}}^s$, $\tilde T_{\mathrm{aug}}^s$, and $T_{\mathrm{aug}}^s$, respectively, obtaining $\mathcal L_{v,\mathrm{aug}}^s$.

\noindent\textbf{Adversarial image generation.}
We backpropagate through trajectory mixing and ICLAW, holding the earlier images and sampled quantities fixed, and apply an MI-FGSM-style update~\cite{dong2018boosting}:
\begin{equation}
\label{eq:iclawa_momentum_update}
\begin{aligned}
d^s&=\nabla_{\tilde v^s}\mathcal L_{v,\mathrm{aug}}^s,\\
g^{s+1}&=\mu g^s+\frac{d^s}{\lVert d^s\rVert_1},\\
\tilde v^{s+1}
&=\operatorname{clip}_{v,\epsilon_v}
\left(\tilde v^s+\eta\,\operatorname{sign}(g^{s+1})\right).
\end{aligned}
\end{equation}
Here, $\mu$ is the momentum coefficient, $\eta$ is the step size, and $\operatorname{clip}_{v,\epsilon_v}$ projects onto $B[v,\epsilon_v]$. The initial momentum $g^0$ of each later image stage is inherited from the preceding stage. After $N_{\mathrm{alt}}$ rounds, we return the final adversarial image and caption set $(\tilde v,\tilde T)$.


\section{Understanding Adversarial Transferability}
\label{sec:ldhm_transferability}

We examine how adversarial retrieval rankings transfer from the surrogate to a target model. The analysis relates the surrogate adversarial margin to its cross-model discrepancy and provides a basis for studying the deformation intensity $\rho$ introduced in Section~\ref{sec:construction}.

\noindent\textbf{Adversarial margins and cross-model discrepancy.}
For a retrieval query $q$, let $\mathcal P(q)$ and $\mathcal N(q)$ denote the nonempty sets of valid matches and mismatched candidates, respectively. This formulation covers both text retrieval, with image queries and caption candidates, and image retrieval, with caption queries and image candidates. All valid matches are included in $\mathcal P(q)$, allowing an image to have multiple correct captions. Let $s_m(q,c)$ denote the final retrieval score assigned by model $m\in\{\mathrm{sur},\mathrm{tgt}\}$ to candidate $c$ for query $q$, with larger scores indicating higher ranks.

Define the adversarial margin as
\begin{equation}
\label{eq:ldhm_margin}
M_m(q)
=\max_{c\in\mathcal N(q)}s_m(q,c)
-\max_{c\in\mathcal P(q)}s_m(q,c).
\end{equation}
Each model selects its maxima independently. Thus, $M_m(q)>0$ means that an incorrect candidate outranks every valid match, guaranteeing a top-1 retrieval error. The absolute cross-model margin discrepancy is
\begin{equation}
\label{eq:ldhm_discrepancy}
D(q)=\left|M_{\mathrm{sur}}(q)-M_{\mathrm{tgt}}(q)\right|.
\end{equation}

\noindent\textbf{The LDHM condition.}
We say that an adversarial query satisfies the \emph{low-discrepancy, high-margin (LDHM) condition} if
\begin{equation}
\label{eq:ldhm_condition}
M_{\mathrm{sur}}(q)>D(q).
\end{equation}
This condition guarantees a top-1 retrieval error on the target model. Indeed, the definition of $D(q)$ gives
\begin{equation}
\label{eq:ldhm_query_bound}
M_{\mathrm{tgt}}(q)
\ge M_{\mathrm{sur}}(q)-D(q)>0.
\end{equation}
LDHM is sufficient but not necessary for successful transfer. It captures the case where the surrogate adversarial margin is large enough to withstand the cross-model discrepancy. A small discrepancy alone does not ensure this outcome, since both models may have nonpositive margins.

\noindent\textbf{Implications for deformation intensity.}
For each retrieval direction, consider a fixed set of $N$ evaluation queries $q_1,\ldots,q_N$. Define the average adversarial margin and the average absolute cross-model margin discrepancy (AACMD) as
\begin{equation}
\label{eq:ldhm_averages}
\begin{aligned}
\overline M_m&=\frac1N\sum_{i=1}^{N}M_m(q_i),\\
\operatorname{AACMD}&=\frac1N\sum_{i=1}^{N}D(q_i).
\end{aligned}
\end{equation}
The first inequality in Eq.~\eqref{eq:ldhm_query_bound} holds for every query, regardless of whether LDHM is satisfied. Averaging it yields
\begin{equation}
	\label{eq:ldhm_average_bound}
	\overline M_{\mathrm{tgt}}
	\ge B
	:=\overline M_{\mathrm{sur}}-\operatorname{AACMD}.
\end{equation}


\noindent\textbf{Intuition behind the intensity trade-off.}
Stronger deformation can reduce surrogate-specific dependence and AACMD, but the proxy signals for $\mathcal L_t$ and $\mathcal L_v$ may align less well with the objectives at undeformed inputs, weakening $\overline M_{\mathrm{sur}}$. Thus, $B$ increases only when discrepancy reduction exceeds margin loss, motivating moderate intensity.

Note that $B$ bounds the average target margin without determining its trend or ASR. We examine these relationships empirically in Section~\ref{sec:parameter-analysis}, using AACMD and $B$ as diagnostics after attack generation.

\begin{table*}[t]
\centering
\caption{Performance comparison with state-of-the-art attacks on image--text retrieval (ITR) over Flickr30K. ``Source'' denotes the VLP model used to craft the multimodal adversarial examples. Attack success rates (ASR, \%) are reported at R@1 for both text retrieval (TR) and image retrieval (IR). ``Average'' refers to the mean ASR across the black-box VLP models.}
\label{tab:cross_model_attack}
\small
\setlength{\tabcolsep}{3pt}
\renewcommand{\arraystretch}{1.0}
\begin{tabular*}{\textwidth}{@{\extracolsep{\fill}}l|l|rr|rr|rr|rr|rr@{}}
\hline
\multirow{2}{*}{\textbf{Source}} & \multirow{2}{*}{\textbf{Attack}}
& \multicolumn{2}{c|}{ALBEF} & \multicolumn{2}{c|}{TCL}
& \multicolumn{2}{c|}{CLIP$_{\mathrm{ViT}}$} & \multicolumn{2}{c|}{CLIP$_{\mathrm{CNN}}$}
& \multicolumn{2}{c}{Average} \\
& & TR R@1 & IR R@1 & TR R@1 & IR R@1
& TR R@1 & IR R@1 & TR R@1 & IR R@1 & TR R@1 & IR R@1 \\
\hline
\multirow{11}{*}{ALBEF} & PGD & 93.74 & 94.43 & 24.03 & 27.90 & 10.67 & 15.82 & 14.05 & 19.11 & 16.25 & 20.94 \\
 & SGA & 99.90 & 99.93 & 87.88 & 88.05 & 36.69 & 46.78 & 39.59 & 49.78 & 54.72 & 61.54 \\
 & DRA & 99.90 & 99.93 & 91.57 & 91.36 & 46.26 & 56.80 & 49.55 & 59.01 & 62.46 & 69.06 \\
 & SA-AET & 99.90 & 99.98 & 96.42 & 96.02 & 55.58 & 63.89 & 57.22 & 65.59 & 69.74 & 75.17 \\
 & HQA-VLAttack & \textbf{100} & \textbf{100} & 97.58 & 96.45 & 52.64 & 63.92 & 57.22 & 67.34 & 69.15 & 75.90 \\
 & SADCA & \textbf{100} & \textbf{100} & 98.52 & 97.83 & 81.10 & 82.83 & 85.44 & 86.11 & 88.35 & 88.92 \\
 & \textbf{ICLA-CA (ours)} & \textbf{100} & 99.98 & \textbf{99.16} & \textbf{99.19} & \textbf{96.56} & \textbf{96.07} & \textbf{95.40} & \textbf{95.95} & \textbf{97.04} & \textbf{97.07} \\
\hline
\multirow{11}{*}{TCL} & PGD & 35.77 & 41.67 & 99.37 & 99.33 & 10.18 & 16.30 & 14.81 & 21.10 & 20.25 & 26.36 \\
 & SGA & 92.40 & 92.77 & \textbf{100} & \textbf{100} & 36.81 & 46.97 & 41.89 & 51.53 & 57.03 & 63.76 \\
 & DRA & 95.20 & 95.58 & \textbf{100} & \textbf{100} & 47.24 & 57.28 & 52.23 & 62.23 & 64.89 & 71.70 \\
 & SA-AET & 98.85 & 98.50 & \textbf{100} & \textbf{100} & 56.20 & 63.47 & 59.77 & 67.86 & 71.61 & 76.61 \\
 & HQA-VLAttack & 97.29 & 97.54 & \textbf{100} & \textbf{100} & 56.20 & 64.98 & 61.17 & 69.91 & 71.55 & 77.48 \\
 & SADCA & \textbf{99.58} & \textbf{99.56} & \textbf{100} & \textbf{100} & 78.28 & 83.18 & 86.46 & 88.71 & 88.11 & 90.48 \\
 & \textbf{ICLA-CA (ours)} & 98.85 & 99.04 & \textbf{100} & \textbf{100} & \textbf{94.85} & \textbf{95.04} & \textbf{95.66} & \textbf{95.33} & \textbf{96.45} & \textbf{96.47} \\
\hline
\multirow{11}{*}{CLIP$_{\mathrm{ViT}}$} & PGD & 3.13 & 6.48 & 4.43 & 8.83 & 69.33 & 84.79 & 13.03 & 17.43 & 6.86 & 10.91 \\
 & SGA & 22.42 & 34.59 & 25.08 & 36.45 & \textbf{100} & \textbf{100} & 53.26 & 61.10 & 33.59 & 44.05 \\
 & DRA & 27.84 & 42.84 & 27.82 & 44.60 & \textbf{100} & \textbf{100} & 64.88 & 69.50 & 40.18 & 52.31 \\
 & SA-AET & 36.60 & 50.44 & 39.20 & 51.10 & \textbf{100} & \textbf{100} & 71.01 & 74.10 & 48.94 & 58.55 \\
 & HQA-VLAttack & 44.94 & 58.37 & 46.58 & 60.05 & \textbf{100} & \textbf{100} & 87.48 & 89.43 & 59.67 & 69.28 \\
 & SADCA & 87.07 & 89.20 & 87.04 & 87.98 & \textbf{100} & \textbf{100} & \textbf{97.90} & 97.46 & 90.67 & 91.55 \\
 & \textbf{ICLA-CA (ours)} & \textbf{91.14} & \textbf{92.31} & \textbf{92.41} & \textbf{91.90} & \textbf{100} & \textbf{100} & 97.19 & \textbf{97.70} & \textbf{93.58} & \textbf{93.97} \\
\hline
\multirow{11}{*}{CLIP$_{\mathrm{CNN}}$} & PGD & 2.29 & 6.15 & 4.53 & 8.88 & 5.40 & 12.08 & 89.78 & 93.04 & 4.07 & 9.04 \\
 & SGA & 15.64 & 28.06 & 18.02 & 33.07 & 39.92 & 51.45 & 99.87 & 99.90 & 24.53 & 37.53 \\
 & DRA & 19.50 & 34.59 & 21.60 & 37.88 & 48.47 & 59.12 & 99.87 & 99.90 & 29.86 & 43.86 \\
 & SA-AET & 23.98 & 38.28 & 27.29 & 41.81 & 54.11 & 64.21 & \textbf{100} & 99.97 & 35.13 & 48.10 \\
 & HQA-VLAttack & 29.41 & 45.98 & 31.51 & 50.00 & 72.15 & 78.83 & \textbf{100} & 99.97 & 44.36 & 58.27 \\
 & SADCA & 49.43 & 60.55 & 55.53 & 63.19 & 77.18 & 79.57 & \textbf{100} & \textbf{100} & 60.71 & 67.77 \\
 & \textbf{ICLA-CA (ours)} & \textbf{75.29} & \textbf{78.88} & \textbf{75.13} & \textbf{81.33} & \textbf{93.99} & \textbf{93.46} & \textbf{100} & \textbf{100} & \textbf{81.47} & \textbf{84.56} \\
\hline
\end{tabular*}
\label{tab:flickr30k-transfer}
\end{table*}

\begin{table*}[t]
\centering
\caption{Cross-task transfer from image--text retrieval (ITR) to visual grounding (VG) on RefCOCO+ and to image captioning (IC) on MSCOCO, with ALBEF as the source model. For VG, grounding accuracy (\%) is reported at IoU $>0.5$ on Val, TestA, and TestB; for IC, caption-quality metrics are reported on model BLIP.}
\label{tab:cross_task_transfer}

\small
\setlength{\tabcolsep}{5pt}
\renewcommand{\arraystretch}{0.95}

\begin{tabular*}{0.95\textwidth}{
@{\extracolsep{\fill}}l|ccc|ccccc@{}
}
\toprule
\multirow{2}{*}{\textbf{Attack}}
& \multicolumn{3}{c|}{ITR$\rightarrow$VG}
& \multicolumn{5}{c}{ITR$\rightarrow$IC} \\
& Val$\downarrow$
& TestA$\downarrow$
& TestB$\downarrow$
& B@4$\downarrow$
& METEOR$\downarrow$
& ROUGE-L$\downarrow$
& CIDEr$\downarrow$
& SPICE$\downarrow$ \\
\midrule
Clean
& 58.46 & 65.89 & 46.25
& 39.70 & 31.00 & 60.00 & 133.30 & 23.80 \\
SGA
& 50.56 & 57.42 & 40.66
& 28.00 & 24.60 & 51.20 & 91.40 & 17.70 \\
DRA
& 49.70 & 56.32 & 40.54
& 27.20 & 24.20 & 50.70 & 88.30 & 17.20 \\
SA-AET
& 47.44 & 53.27 & 38.58
& 21.00 & 20.50 & 45.20 & 65.70 & 13.60 \\
HQA-VLAttack
& \textbf{33.56} & \textbf{37.83} & \textbf{30.46}
& 18.18 & 18.90 & 42.90 & 54.96 & 11.71 \\
SADCA
& 46.78 & 52.41 & 37.10
& 17.40 & 17.90 & 42.20 & 50.30 & 10.70 \\
\textbf{ICLA-CA (ours)}
& 40.61 & 46.12 & 34.04
& \textbf{8.76} & \textbf{12.15} & \textbf{34.17}
& \textbf{19.96} & \textbf{4.82} \\
\bottomrule
\end{tabular*}
\end{table*}   

\section{Experiments}
\label{sec:experiments}

\subsection{Experimental Setting}
\label{sec:experimental-setup}

\begin{table*}[t]
\centering
\caption{Ablation of mixup (mixing within trajectory triangles) and ICLAW using CLIP$_{\mathrm{CNN}}$ as the surrogate model. Average is computed over the three black-box target models only.}
\label{tab:ablation_mixup_iclaw}
\small
\setlength{\tabcolsep}{3pt}
\renewcommand{\arraystretch}{0.95}

\begin{tabular*}{\textwidth}{
@{\extracolsep{\fill}}cc|cc|cc|cc|cc|cc@{}
}
\toprule
\multirow{2}{*}{+ Mixup}
& \multirow{2}{*}{+ ICLAW}
& \multicolumn{2}{c|}{ALBEF}
& \multicolumn{2}{c|}{TCL}
& \multicolumn{2}{c|}{CLIP$_{\mathrm{ViT}}$}
& \multicolumn{2}{c|}{CLIP$_{\mathrm{CNN}}$}
& \multicolumn{2}{c}{Average} \\
& & TR R@1 & IR R@1
  & TR R@1 & IR R@1
  & TR R@1 & IR R@1
  & TR R@1 & IR R@1
  & TR R@1 & IR R@1 \\
\midrule

$\times$ & $\times$
& 15.43 & 28.41
& 18.76 & 31.93
& 35.95 & 46.49
& \textbf{100} & \textbf{100}
& 23.38 & 35.61 \\

$\checkmark$ & $\times$
& 18.25 & 31.78
& 21.50 & 35.83
& 44.45 & 50.81
& \textbf{100} & \textbf{100}
& 28.07 & 39.47 \\

$\times$ & $\checkmark$
& 67.15 & 72.68
& 70.60 & 75.26
& 89.69 & 90.62
& \textbf{100} & \textbf{100}
& 75.81 & 79.52 \\

$\checkmark$ & $\checkmark$
& \textbf{75.29} & \textbf{78.88}
& \textbf{75.13} & \textbf{81.33}
& \textbf{93.99} & \textbf{93.46}
& \textbf{100} & \textbf{100}
& \textbf{81.47} & \textbf{84.56} \\

\bottomrule
\end{tabular*}
\end{table*}   

\noindent\textbf{Datasets and models.}
We evaluate ICLA-CA on three widely used vision--language benchmarks: Flickr30K \cite{PWCC15}, MSCOCO \cite{LMBH14}, and RefCOCO+ \cite{YPYB16}. Flickr30K and MSCOCO are used to examine cross-model adversarial transferability on image--text retrieval; MSCOCO is further adopted to evaluate cross-task transfer to image captioning, and RefCOCO+ is used to assess cross-task transfer to visual grounding. To cover two representative families of VLP architectures, we consider fusion-based and alignment-based models: ALBEF \cite{LSGJ21} and TCL \cite{yang2022tcl} serve as fusion-based models, and CLIP$_{\mathrm{CNN}}$ and CLIP$_{\mathrm{ViT}}$ \cite{RKHR21} as alignment-based models.

\begin{table*}[t]
\centering
\caption{ICLAW as a plug-and-play augmentation module for other attacks. ``Original'' denotes each attack's original augmentation, which is replaced by ICLAW with all other settings unchanged. CLIP$_{\mathrm{CNN}}$ is used as the surrogate model.}
\label{tab:iclaw_plugin}
\small
\setlength{\tabcolsep}{2.5pt}
\renewcommand{\arraystretch}{0.95}

\begin{tabular*}{\textwidth}{
@{\extracolsep{\fill}}ll|cc|cc|cc|cc|cc@{}
}
\toprule
\multirow{2}{*}{\textbf{Attack}}
& \multirow{2}{*}{\textbf{Augmentation}}
& \multicolumn{2}{c|}{ALBEF}
& \multicolumn{2}{c|}{TCL}
& \multicolumn{2}{c|}{CLIP$_{\mathrm{ViT}}$}
& \multicolumn{2}{c|}{CLIP$_{\mathrm{CNN}}$}
& \multicolumn{2}{c}{Average} \\
& & TR R@1 & IR R@1
  & TR R@1 & IR R@1
  & TR R@1 & IR R@1
  & TR R@1 & IR R@1
  & TR R@1 & IR R@1 \\
\midrule

\multirow{2}{*}{SGA}
& Original
& 15.64 & 28.06
& 18.02 & 33.07
& 39.92 & 51.45
& \textbf{99.87} & 99.90
& 24.53 & 37.53 \\
& ICLAW
& \textbf{20.54} & \textbf{34.40}
& \textbf{25.92} & \textbf{38.62}
& \textbf{48.96} & \textbf{58.38}
& \textbf{99.87} & \textbf{99.93}
& \textbf{31.81} & \textbf{43.80} \\
\midrule

\multirow{2}{*}{DRA}
& Original
& 19.50 & 34.59
& 21.60 & 37.88
& 48.47 & 59.12
& 99.87 & \textbf{99.90}
& 29.86 & 43.86 \\
& ICLAW
& \textbf{26.17} & \textbf{38.82}
& \textbf{27.29} & \textbf{42.69}
& \textbf{54.97} & \textbf{63.92}
& \textbf{100} & 99.66
& \textbf{36.14} & \textbf{48.48} \\
\midrule

\multirow{2}{*}{SA-AET}
& Original
& 23.98 & 38.28
& 27.29 & 41.81
& 54.11 & 64.21
& \textbf{100} & \textbf{99.97}
& 35.13 & 48.10 \\
& ICLAW
& \textbf{29.20} & \textbf{43.38}
& \textbf{32.35} & \textbf{47.71}
& \textbf{59.75} & \textbf{66.46}
& 99.87 & 99.90
& \textbf{40.43} & \textbf{52.52} \\
\midrule

\multirow{2}{*}{HQA-VLAttack}
& Original
& 29.41 & 45.98
& 31.51 & 50.00
& 72.15 & 78.83
& \textbf{100} & 99.97
& 44.36 & 58.27 \\
& ICLAW
& \textbf{33.68} & \textbf{50.42}
& \textbf{35.83} & \textbf{53.38}
& \textbf{75.21} & \textbf{80.19}
& \textbf{100} & \textbf{100}
& \textbf{48.24} & \textbf{61.33} \\
\midrule

\multirow{2}{*}{SADCA}
& Original
& 49.43 & 60.55
& 55.53 & 63.19
& 77.18 & 79.57
& \textbf{100} & \textbf{100}
& 60.71 & 67.77 \\
& ICLAW
& \textbf{57.56} & \textbf{66.79}
& \textbf{63.86} & \textbf{70.50}
& \textbf{85.40} & \textbf{87.24}
& \textbf{100} & \textbf{100}
& \textbf{68.94} & \textbf{74.84} \\
\bottomrule
\end{tabular*}
\end{table*}  

\noindent\textbf{Attack configuration.}
For text perturbations, we adopt BERT-Attack \cite{LMGX20} and modify at most one word per sentence ($\epsilon_t=1$), with the candidate word list restricted to the top $W=10$ candidates. For image perturbations, the perturbation budget is set to $\epsilon_v=8/255$ and the step size to $\eta=2/255$. We run $N_{\mathrm{alt}}=5$ dynamic interaction rounds, each consisting of $N_{\mathrm{img}}=10$ image update steps. The momentum factor, text and image negative-sample weights, and number of negative samples are set to $\mu=1$, $\lambda_t=\lambda_v=0.2$, and $K_{\mathrm{neg}}=20$, respectively. The trajectory triangle is initialized from two distinct random noise samples; mixed images are then generated via mixup, followed by ICLAW augmentation at an intensity of 0.28. All experiments are conducted on four NVIDIA RTX 5090 GPUs. Additional implementation details and source code are provided in the supplementary material.

\noindent\textbf{Evaluation metrics.}
For image--text retrieval, we report the Rank-1 (R@1) attack success rate (ASR) for text retrieval (TR) and image retrieval (IR), defined as the proportion of evaluated examples that successfully fool the target model; a higher ASR indicates a stronger attack. The average ASR is computed over the three black-box target models, excluding the source model. For visual grounding, we report grounding accuracy with predictions considered correct at an IoU \cite{EVWW10} threshold of 0.5. For image captioning, we use standard captioning metrics \cite{PRWZ02,BLMA05,LRAP04,VLPC15,AFJG16} to evaluate captions generated by BLIP \cite{LLXH22}.

\subsection{Experimental Results}
\label{sec:experimental-results}

\noindent\textbf{Cross-model adversarial transferability.}
Each of the four VLP models serves in turn as the source model, and the generated adversarial examples are transferred to the remaining three models as black-box targets. As shown in Table~\ref{tab:flickr30k-transfer}, ICLA-CA attains the highest average black-box ASR for both TR and IR across all four source models on Flickr30K.

Compared with SADCA~\cite{SADCA}, ICLA-CA improves the average TR and IR ASR by 20.76 and 16.79 percentage points, respectively, with CLIP$_{\mathrm{CNN}}$ as the source model. The gains are 25.86 and 18.33 percentage points for transfer to ALBEF, and 16.81 and 13.89 percentage points for transfer to CLIP$_{\mathrm{ViT}}$. Similar improvements are observed on MSCOCO. Detailed MSCOCO results and additional Flickr30K results at different retrieval ranks are provided in the appendix.

\noindent\textbf{Cross-task transfer to image captioning (IC) and visual grounding (VG).}
As shown in Table~\ref{tab:cross_task_transfer}, ICLA-CA induces the largest degradation across all five IC metrics, which corresponds to the strongest disruption of captioning quality among the evaluated attacks. On VG, it produces the second-greatest reduction in grounding accuracy across all three splits, surpassed only by HQA-VLAttack \cite{LLXX26}.

\noindent\textbf{Transfer to Large Vision--Language Models (LVLMs).}
We evaluate transferability to eight LVLMs (four open-source and four closed-source), using ALBEF as the surrogate model. Each target receives the adversarial image and the prompt ``Does the image depict `\ldots'? Answer only Yes or No.'', with the adversarial text inserted into the placeholder. ICLA-CA achieves the highest average ASR of 77.75\%, ranking first on all four open-source targets and one closed-source target, and second on the remaining three. Full results are deferred to the supplementary material.

\subsection{Effect of ICLAW Intensity on Transferability}
\label{sec:parameter-analysis}

We examine the effect of ICLAW augmentation intensity using CLIP$_{\mathrm{CNN}}$ as the surrogate model and CLIP$_{\mathrm{ViT}}$ as the target model, varying the intensity from 0 to 1 in increments of 0.01. As shown in Figure~\ref{LDHM}(a), ASR@1 averaged over TR and IR first increases and then decreases, peaking around 0.28.
\begin{figure}[H]
	\centering
	\includegraphics[width=0.99\columnwidth]{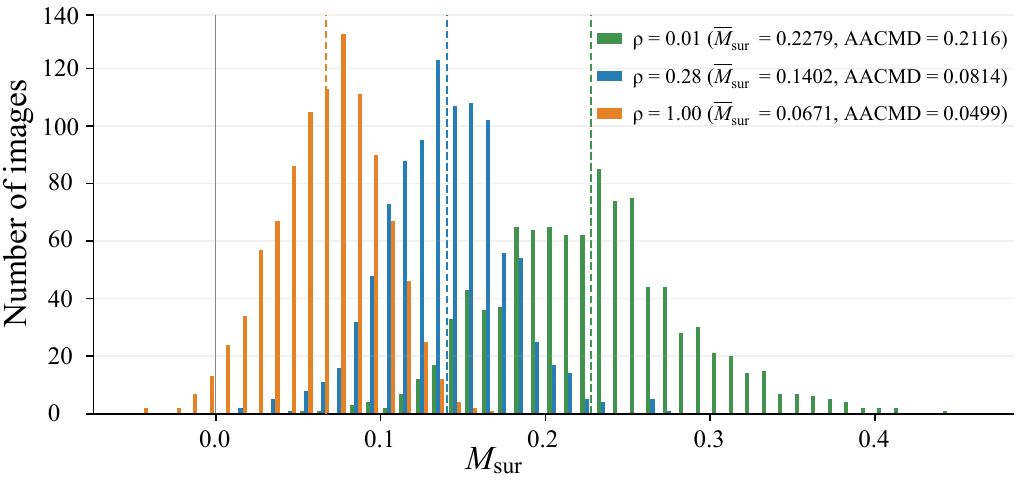}  
	\caption{Distributions of the surrogate TR adversarial margin $M_{\mathrm{sur}}$ at three ICLAW intensities $\rho\in\{0.01,0.28,1.00\}$. They are over all evaluated Flickr30K images with CLIP$_{\mathrm{CNN}}$ as the surrogate and CLIP$_{\mathrm{ViT}}$ as the target. Colored dashed lines mark mean margins. The legend also reports AACMD.}
	\label{fig:margin_distribution}
\end{figure}
\begin{figure}[H]
	\centering
	\includegraphics[width=0.99\columnwidth]{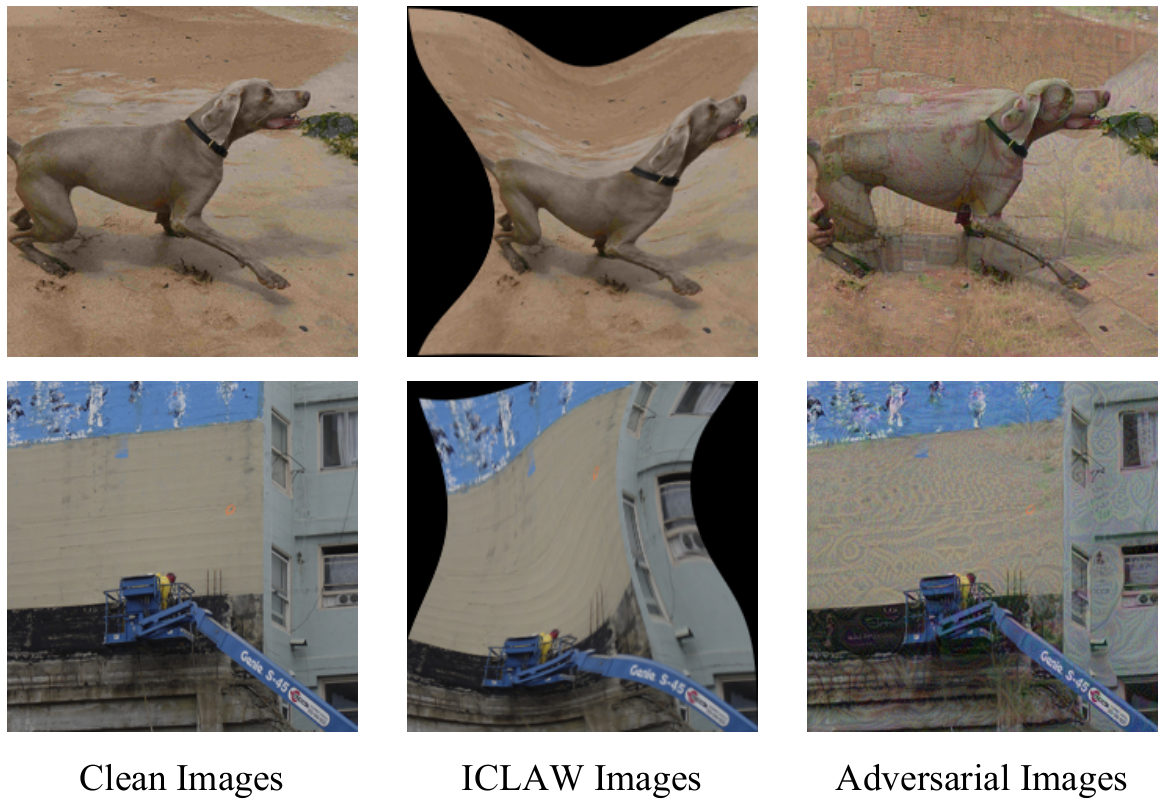}
	\caption{Visual examples of clean and ICLAW-augmented images, as well as adversarial images generated by ICLA-CA.}
	\label{fig:iclaw_visualization} 
\end{figure}
To understand this behavior, we examine the average surrogate-model adversarial margin $\overline{M}_{\mathrm{sur}}$ and the average absolute cross-model margin discrepancy (AACMD). Both decrease as the intensity increases, while their difference, $B=\overline{M}_{\mathrm{sur}}-\mathrm{AACMD}$, first increases and then decreases, following the same overall trend as ASR@1. In particular, both ASR@1 and $B$ remain consistently high over the moderate-intensity interval $[0.2,0.35]$ within the yellow-shaded region. This pattern supports a trade-off: stronger deformation reduces cross-model discrepancy but also weakens the surrogate-model adversarial margin. Moderate intensity provides a favorable balance between these two quantities, yielding stronger adversarial transferability. We empirically choose $\rho=0.28$ based on the intensity analysis for CLIP$_{\mathrm{CNN}}\rightarrow$CLIP$_{\mathrm{ViT}}$ on Flickr30K, where it yields high transferability, and keep this value fixed across all other model pairs, datasets, and tasks.

\noindent\textbf{Distribution of adversarial margins.}
Figure~\ref{fig:margin_distribution} complements the average statistics with distributions of per-image surrogate margins for TR. At low ICLAW intensity ($\rho=0.01$), large surrogate margins coexist with high AACMD, indicating substantial cross-model margin discrepancies. At high intensity ($\rho=1.00$), AACMD is smaller, but many margins concentrate near zero. 
When the absolute cross-model discrepancy equals or exceeds the positive surrogate margin, the LDHM condition no longer guarantees transfer; negative margins mean the attack failed on the surrogate itself. Moderate intensity ($\rho=0.28$) retains larger positive margins than high intensity while reducing AACMD relative to low intensity. Figure~\ref{fig:iclaw_visualization} illustrates the deformed views used during attack optimization and the final adversarial images, which retain the spatial layout of the clean inputs.

\subsection{Ablation Study}
\label{sec:ablation-study}

\noindent\textbf{Effects of the mixup and ICLAW components.}
Table~\ref{tab:ablation_mixup_iclaw} evaluates the contributions of the previously described mixing within trajectory triangles (mixup) and ICLAW. ICLAW provides the main transferability gain: relative to the configuration without either component, ICLAW alone increases the average black-box ASR@1 from 23.38\% to 75.81\% for TR and from 35.61\% to 79.52\% for IR. Adding mixup further improves these averages by 5.66 and 5.04 percentage points, respectively, demonstrating its complementary contribution. Combining both components achieves the highest ASR@1 across all three black-box target models for both tasks.

\noindent\textbf{ICLAW across attack frameworks.}
We replace the original augmentation in five attacks with ICLAW at the same fixed intensity of 0.28, keeping all other settings unchanged. Here, SADCA with ICLAW retains the original 10 augmented views, whereas our ICLAW ablation without mixup uses 20. As shown in Table~\ref{tab:iclaw_plugin}, ICLAW improves ASR@1 on all three black-box target models for both TR and IR across all five attacks. The average gains range from 3.88 to 8.23 percentage points for TR and from 3.06 to 7.07 percentage points for IR. These consistent improvements support the applicability of ICLAW across different attack frameworks.

\section{Conclusion}
We presented ICLA-CA, which couples intensity-controlled local affine warping with trajectory mixing and contrastive optimization for transferable vision--language attacks. Our study reveals a trade-off: stronger deformation narrows the surrogate--target margin discrepancy yet weakens the surrogate adversarial margin, with transferability peaking at moderate intensity. The LDHM condition accounts for both effects. Against existing attack baselines, ICLA-CA substantially improves retrieval transferability, and the resulting perturbations carry over to other tasks and to large vision--language models. Beyond the full attack, substituting ICLAW, the deformation operator we design for ICLA-CA, for the input transformations of existing attacks consistently improves their transferability as well.

\clearpage
\setcounter{page}{1}
\maketitlesupplementary

\section{Algorithms and Implementation Details}
\label{sec:supp_implementation}

\paragraph{ICLA-CA and ICLAW algorithms.}
Algorithm~\ref{alg:icla_ca} summarizes the full attack, ICLA-CA, and
Algorithm~\ref{alg:iclaw} summarizes how ICLAW constructs a single view.
Following the notation of Secs.~3.2 and 3.3, each alternating round in
ICLA-CA first updates the captions under the word-substitution budget and then optimizes
the image using trajectory-mixed, ICLAW-transformed views.
Text updates restart from the original captions in each round,
while image momentum is retained across rounds.
Each image update is projected onto $B[v,\epsilon_v]$
relative to the original clean image. ICLAW uses the supplied parameters $\xi$ to
construct each view by local displacement blending, RMS normalization, and backward sampling.

\begin{algorithm}[t]
\caption{ICLA-CA}
\label{alg:icla_ca}
\small
\begin{algorithmic}[1]
\Require Surrogate image/text encoders; clean image $v$ and paired captions $T$;
negative sets $V_{\mathrm{neg}},T_{\mathrm{neg}}$; budgets $\epsilon_v,\epsilon_t$;
rounds $N_{\mathrm{alt}}$, image steps $N_{\mathrm{img}}$, views $K_{\mathrm{mix}}$;
step size $\eta$, momentum $\mu$, intensity $\rho$; objectives $\mathcal L_t,\mathcal L_v$ defined in Sec.~3.3.
\Ensure Adversarial image and captions $(\tilde v,\tilde T)$.
\State Obtain $v_{\mathrm{pos}}\approx\arg\max_{x\in B[v,\epsilon_v]}\operatorname{Cos}(x,T)$.
\State $\tilde v\gets v$, $\tilde T\gets T$, $g\gets0$.
\For{$i=0,\ldots,N_{\mathrm{alt}}-1$}
    \State Starting from each $t\in T$, greedily select admissible substitutions maximizing $\mathcal L_t$ under budget $\epsilon_t$ relative to $t$, with $\tilde v$ fixed; collect $\tilde T$.
    \State $\tilde v^0\gets\operatorname{clip}_{[0,1]}(\tilde v+\delta)$, $\delta\sim\mathcal U[-\epsilon_v,\epsilon_v]$.
    \State $\tilde v^{-1}\gets\operatorname{clip}_{[0,1]}(v+\delta_{\mathrm{aux}})$, $\delta_{\mathrm{aux}}\sim\mathcal U[-16/255,16/255]$.
    \State Sample $(a_k,b_k,c_k)\sim\operatorname{Dirichlet}(1,1,1)$ for $k=1,\ldots,K_{\mathrm{mix}}$.
    \For{$s=0,\ldots,N_{\mathrm{img}}-1$}
        \State $z_k^s\gets a_kv+b_k\tilde v^{s-1}+c_k\tilde v^s$, $k=1,\ldots,K_{\mathrm{mix}}$.
        \State Independently sample the parameters in $\xi_k^s=\{(q_j,A_j,\tau_j)\}_{j=1}^{K_{\mathrm{reg}}}$ for every view, uniformly within the ranges in Sec.~3.2.
        \State $\tilde V_{\mathrm{aug}}^s\gets\{\mathcal W_{\mathrm{ICLAW}}(z_k^s;\xi_k^s,\rho)\}_{k=1}^{K_{\mathrm{mix}}}$.
        \State Independently permute $T$ and $\tilde T$; concatenate each caption with its permuted partner to form $T_{\mathrm{aug}}^s$ and $\tilde T_{\mathrm{aug}}^s$.
        \State Form $\mathcal L_{v,\mathrm{aug}}^s$ by replacing $(\tilde v,\tilde T,T)$ in $\mathcal L_v$ with $(\tilde V_{\mathrm{aug}}^s,\tilde T_{\mathrm{aug}}^s,T_{\mathrm{aug}}^s)$.
        \State $d^s\gets\nabla_{\tilde v^s}\mathcal L_{v,\mathrm{aug}}^s$ through mixing and ICLAW, holding earlier images and sampled quantities fixed.
        \State $g\gets\mu g+d^s/\lVert d^s\rVert_1$.
        \State $\tilde v^{s+1}\gets\operatorname{clip}_{v,\epsilon_v}\bigl(\tilde v^s+\eta\operatorname{sign}(g)\bigr)$.
    \EndFor
    \State $\tilde v\gets\tilde v^{N_{\mathrm{img}}}$.
\EndFor
\State \Return $(\tilde v,\tilde T)$.
\end{algorithmic}
\end{algorithm}

\begin{algorithm}[t]
\caption{ICLAW: intensity-controlled local affine warping}
\label{alg:iclaw}
\small
\begin{algorithmic}[1]
\Require Image $I\in\mathbb R^{H\times W\times C}$, normalized pixel-center grid $\Omega\subset(-1,1)^2$, intensity $\rho\geq0$, and sampled parameters $\xi=\{(q_j,A_j,\tau_j)\}_{j=1}^{K_{\mathrm{reg}}}$; $K_{\mathrm{reg}}=3$, $\sigma=0.4$, $\varepsilon_{\mathrm{num}}=10^{-8}$.
\Ensure Warped image $\mathcal W_{\mathrm{ICLAW}}(I;\xi,\rho)$.
\For{$j=1,\ldots,K_{\mathrm{reg}}$}
    \State Use $(q_j,A_j,\tau_j)$ from $\xi$.
    \State $d_j(p)\gets A_j(p-q_j)+\tau_j$, $p\in\Omega$.
    \State $w_j(p)\gets\exp\bigl(-\lVert p-q_j\rVert_2^2/(2\sigma^2)\bigr)$.
\EndFor
\State $u(p)\gets\displaystyle\frac{\sum_{j=1}^{K_{\mathrm{reg}}}w_j(p)d_j(p)}{1+\sum_{j=1}^{K_{\mathrm{reg}}}w_j(p)}$.
\State $r(u)\gets\displaystyle\sqrt{\frac{1}{HW}\sum_{p\in\Omega}\lVert u(p)\rVert_2^2}$.
\State $\widehat u(p)\gets\rho u(p)/\max(r(u),\varepsilon_{\mathrm{num}})$.
\State \Return $\{\operatorname{Bilinear}(I,p+\widehat u(p))\}_{p\in\Omega}$, with zero padding outside the image.
\end{algorithmic}
\end{algorithm}

\paragraph{Implementation settings.}
Following the notation in Secs.~3.2 and 3.3, we set
$K_{\mathrm{mix}}=20$ and $\sigma=0.4$.
The mixing coefficients are sampled as
$(a_k,b_k,c_k)\sim\operatorname{Dirichlet}(1,1,1)$
once per image optimization stage and remain fixed within that stage.
Region centers, local displacement matrices, and translation vectors
are sampled independently and uniformly within the ranges in Sec.~3.2
for each view and image step, then passed to ICLAW as $\xi_k^s$.
The initial auxiliary anchor $\tilde v^{-1}$ is sampled once per
round by adding element-wise uniform noise in $[-16/255,16/255]$
to the clean image and clipping to $[0,1]$; it is shared across all mixtures.
We use bilinear backward sampling with zero padding outside the
image domain. The attack batch size is 1.

\section{Additional Quantitative Results}
\label{sec:supp_quantitative}

\paragraph{Image--text retrieval.}
Tables~\ref{tab:flickr30k_tr} and~\ref{tab:flickr30k_ir} provide
Flickr30K results at R@1, R@5, and R@10 for text retrieval (TR)
and image retrieval (IR), respectively.
Table~\ref{tab:mscoco_transfer} reports both retrieval directions
at R@1 on MSCOCO. All entries are attack success rates (ASR),
so higher values indicate stronger attacks.
Each source-model block includes white-box evaluation on the source
and black-box evaluation on the remaining models; the Average
columns, where provided, exclude the source model.

\begin{table*}[t]
\centering
\caption{Attacks on text retrieval (TR) using Flickr30K. We report attack success rates (ASR, \%) for TR at R@1, R@5, and R@10 under an image perturbation budget of $\epsilon_v=8/255$.}
\label{tab:flickr30k_tr}
\small
\setlength{\tabcolsep}{2pt}
\renewcommand{\arraystretch}{0.95}
\begin{tabular*}{\textwidth}{@{\extracolsep{\fill}}c|c|ccc|ccc|ccc|ccc@{}}
\toprule
\multirow{2}{*}{\textbf{Source}} & \multirow{2}{*}{\textbf{Attack}}
& \multicolumn{3}{c|}{ALBEF} & \multicolumn{3}{c|}{TCL}
& \multicolumn{3}{c|}{CLIP$_{\mathrm{ViT}}$}
& \multicolumn{3}{c}{CLIP$_{\mathrm{CNN}}$} \\
& & TR@1 & TR@5 & TR@10 & TR@1 & TR@5 & TR@10
& TR@1 & TR@5 & TR@10 & TR@1 & TR@5 & TR@10 \\
\midrule
\multirow{13}{*}{ALBEF} & SGA  & 99.90 & 99.70 & 99.70 & 87.88 & 77.79 & 71.74 & 36.69 & 19.83 & 12.40 & 39.59 & 21.88 & 14.83 \\
 & SGA+SIA  & 99.79 & 99.50 & 99.20 & 94.10 & 88.74 & 85.07 & 47.48 & 29.60 & 21.75 & 53.77 & 34.46 & 24.82 \\
 & SGA(LI)+SIA  & \textbf{100.00} & \textbf{100.00} & \textbf{100.00} & 99.37 & 98.29 & 97.80 & 49.82 & 32.40 & 23.68 & 54.79 & 35.31 & 28.01 \\
 & LSSA & 99.90 & - & - & 96.00 & - & - & 54.36 & - & - & 54.79 & - & - \\
 & DRA  & 99.90 & 99.70 & 99.70 & 91.57 & 81.31 & 75.95 & 46.26 & 25.44 & 18.60 & 49.55 & 29.49 & 21.22 \\
 & SA-AET  & 99.90 & 99.80 & 99.80 & 96.42 & 92.36 & 89.98 & 55.58 & 34.48 & 26.32 & 57.22 & 39.64 & 28.53 \\
 & SA-AET+SIA  & 99.58 & 99.30 & 98.80 & 95.21 & 90.01 & 85.97 & 64.54 & 41.64 & 34.04 & 66.16 & 44.82 & 36.35 \\
 & SA-AET(LI)  & \textbf{100.00} & \textbf{100.00} & \textbf{100.00} & 98.63 & 97.29 & 96.09 & 60.61 & 38.11 & 30.18 & 62.20 & 41.12 & 32.65 \\
 & SA-AET(LI)+SIA  & \textbf{100.00} & \textbf{100.00} & \textbf{100.00} & \textbf{99.58} & \textbf{98.89} & \textbf{98.50} & 75.71 & 60.12 & 52.13 & 76.25 & 61.21 & 53.66 \\
 & GLEAM & \textbf{100.00} & - & - & 97.79 & - & - & 86.66 & - & - & 86.68 & - & - \\
 & HQA-VLAttack  & \textbf{100.00} & \textbf{100.00} & \textbf{100.00} & 97.58 & 93.97 & 91.38 & 52.64 & 31.26 & 22.97 & 57.22 & 37.53 & 28.53 \\
 & SADCA  & \textbf{100.00} & \textbf{100.00} & \textbf{100.00} & 98.52 & 96.28 & 94.79 & 81.10 & 62.10 & 55.08 & 85.44 & 72.09 & 65.91 \\
 & \textbf{ICLA-CA (ours)}  & \textbf{100.00} & \textbf{100.00} & \textbf{100.00} & 99.16 & 98.49 & 98.00 & \textbf{96.56} & \textbf{92.32} & \textbf{89.53} & \textbf{95.40} & \textbf{91.44} & \textbf{87.13} \\
\midrule
\multirow{13}{*}{TCL} & SGA  & 92.40 & 87.07 & 85.40 & \textbf{100.00} & \textbf{100.00} & 99.90 & 36.81 & 18.59 & 13.11 & 41.89 & 22.73 & 14.93 \\
 & SGA+SIA  & 97.18 & 94.19 & 91.90 & \textbf{100.00} & 99.70 & 99.60 & 53.01 & 33.13 & 27.03 & 58.49 & 41.33 & 32.34 \\
 & SGA(LI)+SIA  & 99.90 & 99.70 & 99.60 & \textbf{100.00} & 99.90 & 99.90 & 52.87 & 33.85 & 26.22 & 62.45 & 44.19 & 36.87 \\
 & LSSA & 98.23 & - & - & \textbf{100.00} & - & - & 53.50 & - & - & 56.45 & - & - \\
 & DRA  & 95.20 & 91.28 & 88.00 & \textbf{100.00} & \textbf{100.00} & 99.80 & 47.24 & 26.48 & 18.90 & 52.23 & 30.76 & 22.97 \\
 & SA-AET  & 98.85 & 96.79 & 95.50 & \textbf{100.00} & \textbf{100.00} & \textbf{100.00} & 56.20 & 34.68 & 25.91 & 59.77 & 39.22 & 30.07 \\
 & SA-AET+SIA  & 97.08 & 93.79 & 92.60 & 99.79 & 99.60 & 99.20 & 67.36 & 49.53 & 40.65 & 70.11 & 54.65 & 46.14 \\
 & SA-AET(LI)  & 99.37 & 98.60 & 98.20 & \textbf{100.00} & \textbf{100.00} & \textbf{100.00} & 56.20 & 37.49 & 28.05 & 62.32 & 42.81 & 32.75 \\
 & SA-AET(LI)+SIA  & \textbf{99.95} & \textbf{99.90} & \textbf{99.80} & \textbf{100.00} & \textbf{100.00} & \textbf{100.00} & 77.04 & 65.52 & 57.52 & 80.20 & 67.86 & 61.59 \\
 & GLEAM & 98.29 & - & - & \textbf{100.00} & - & - & 86.28 & - & - & 87.19 & - & - \\
 & HQA-VLAttack  & 97.29 & 94.59 & 93.00 & \textbf{100.00} & \textbf{100.00} & \textbf{100.00} & 56.20 & 34.16 & 25.91 & 61.17 & 40.06 & 32.03 \\
 & SADCA  & 99.58 & 99.20 & 99.00 & \textbf{100.00} & \textbf{100.00} & \textbf{100.00} & 78.28 & 65.94 & 58.64 & 86.46 & 76.74 & 69.93 \\
 & \textbf{ICLA-CA (ours)}  & 98.85 & 98.10 & 97.90 & \textbf{100.00} & \textbf{100.00} & \textbf{100.00} & \textbf{94.85} & \textbf{90.45} & \textbf{88.21} & \textbf{95.66} & \textbf{91.75} & \textbf{89.19} \\
\midrule
\multirow{13}{*}{CLIP$_{\mathrm{ViT}}$} & SGA  & 22.42 & 9.02 & 5.20 & 25.08 & 9.55 & 6.01 & \textbf{100.00} & \textbf{100.00} & 99.90 & 53.26 & 33.83 & 25.33 \\
 & SGA+SIA  & 44.94 & 25.65 & 19.60 & 47.10 & 27.24 & 20.44 & 99.88 & 99.48 & 99.09 & 81.48 & 65.12 & 55.10 \\
 & SGA(LI)+SIA  & 54.33 & 34.37 & 27.90 & 57.43 & 36.88 & 30.76 & \textbf{100.00} & \textbf{100.00} & \textbf{100.00} & 89.02 & 80.66 & 72.61 \\
 & LSSA & 45.88 & - & - & 45.10 & - & - & \textbf{100.00} & - & - & 77.27 & - & - \\
 & DRA  & 27.84 & 12.73 & 8.10 & 27.82 & 12.46 & 7.52 & \textbf{100.00} & \textbf{100.00} & \textbf{100.00} & 64.88 & 42.49 & 33.47 \\
 & SA-AET  & 36.60 & 20.64 & 16.00 & 39.20 & 20.30 & 14.33 & \textbf{100.00} & \textbf{100.00} & \textbf{100.00} & 71.01 & 50.11 & 41.50 \\
 & SA-AET+SIA  & 54.54 & 36.17 & 30.20 & 58.59 & 38.79 & 31.96 & 99.63 & 99.48 & 98.98 & 83.91 & 69.34 & 62.00 \\
 & SA-AET(LI)  & 45.57 & 28.76 & 21.80 & 46.89 & 27.44 & 21.14 & \textbf{100.00} & \textbf{100.00} & \textbf{100.00} & 78.67 & 60.89 & 52.01 \\
 & SA-AET(LI)+SIA  & 79.04 & 64.33 & 58.40 & 79.35 & 66.33 & 59.72 & \textbf{100.00} & \textbf{100.00} & \textbf{100.00} & 94.76 & 89.32 & 85.79 \\
 & GLEAM & 52.03 & - & - & 50.47 & - & - & 99.88 & - & - & 78.93 & - & - \\
 & HQA-VLAttack  & 44.94 & 23.55 & 16.80 & 46.58 & 27.24 & 19.54 & \textbf{100.00} & \textbf{100.00} & \textbf{100.00} & 87.48 & 72.94 & 63.44 \\
 & SADCA  & 87.07 & 74.85 & 68.40 & 87.04 & 74.07 & 66.93 & \textbf{100.00} & \textbf{100.00} & \textbf{100.00} & \textbf{97.90} & 92.81 & 89.91 \\
 & \textbf{ICLA-CA (ours)}  & \textbf{91.14} & \textbf{84.87} & \textbf{81.10} & \textbf{92.41} & \textbf{83.92} & \textbf{80.66} & \textbf{100.00} & 99.90 & 99.80 & 97.19 & \textbf{95.03} & \textbf{93.00} \\
\midrule
\multirow{13}{*}{CLIP$_{\mathrm{CNN}}$} & SGA  & 15.64 & 5.61 & 3.00 & 18.02 & 6.03 & 2.91 & 39.92 & 20.15 & 13.52 & 99.87 & 99.47 & 99.07 \\
 & SGA+SIA  & 19.29 & 6.11 & 4.00 & 22.76 & 8.34 & 5.21 & 46.50 & 23.88 & 16.16 & 99.62 & 97.99 & 96.81 \\
 & SGA(LI)+SIA  & 20.96 & 9.02 & 5.40 & 22.55 & 11.06 & 7.21 & 47.24 & 26.27 & 19.41 & \textbf{100.00} & 99.68 & 99.38 \\
 & LSSA & 31.49 & - & - & 35.72 & - & - & 64.17 & - & - & \textbf{100.00} & - & - \\
 & DRA  & 19.50 & 6.61 & 4.10 & 21.60 & 7.44 & 3.81 & 48.47 & 26.69 & 17.89 & 99.87 & 99.58 & 99.28 \\
 & SA-AET  & 23.98 & 9.22 & 6.00 & 27.29 & 10.45 & 6.61 & 54.11 & 33.33 & 24.39 & \textbf{100.00} & \textbf{100.00} & 99.90 \\
 & SA-AET+SIA  & 26.80 & 12.63 & 8.70 & 31.61 & 13.77 & 8.52 & 57.18 & 35.62 & 25.20 & 99.49 & 98.31 & 96.70 \\
 & SA-AET(LI)  & 31.07 & 15.03 & 12.00 & 33.19 & 15.08 & 11.62 & 61.72 & 43.09 & 34.45 & \textbf{100.00} & \textbf{100.00} & \textbf{100.00} \\
 & SA-AET(LI)+SIA  & 38.69 & 20.74 & 17.10 & 44.89 & 25.13 & 19.74 & 69.57 & 52.34 & 42.89 & \textbf{100.00} & 99.79 & 99.79 \\
 & GLEAM & 36.81 & - & - & 37.30 & - & - & 62.82 & - & - & \textbf{100.00} & - & - \\
 & HQA-VLAttack  & 29.41 & 12.53 & 8.90 & 31.51 & 13.97 & 9.32 & 72.15 & 52.13 & 42.58 & \textbf{100.00} & 99.89 & 99.79 \\
 & SADCA  & 49.43 & 26.05 & 20.90 & 55.53 & 30.15 & 23.45 & 77.18 & 56.39 & 48.48 & \textbf{100.00} & \textbf{100.00} & \textbf{100.00} \\
 & \textbf{ICLA-CA (ours)}  & \textbf{75.29} & \textbf{60.32} & \textbf{53.30} & \textbf{75.13} & \textbf{62.01} & \textbf{56.51} & \textbf{93.99} & \textbf{85.46} & \textbf{81.20} & \textbf{100.00} & 99.89 & 99.69 \\
\bottomrule
\end{tabular*}
\end{table*}

\begin{table*}[t]
\centering
\caption{Attacks on image retrieval (IR) using Flickr30K. We report attack success rates (ASR, \%) for IR at R@1, R@5, and R@10 under an image perturbation budget of $\epsilon_v=8/255$.}
\label{tab:flickr30k_ir}
\small
\setlength{\tabcolsep}{2pt}
\renewcommand{\arraystretch}{0.95}
\begin{tabular*}{\textwidth}{@{\extracolsep{\fill}}c|c|ccc|ccc|ccc|ccc@{}}
\toprule
\multirow{2}{*}{\textbf{Source}} & \multirow{2}{*}{\textbf{Attack}}
& \multicolumn{3}{c|}{ALBEF} & \multicolumn{3}{c|}{TCL}
& \multicolumn{3}{c|}{CLIP$_{\mathrm{ViT}}$}
& \multicolumn{3}{c}{CLIP$_{\mathrm{CNN}}$} \\
& & IR@1 & IR@5 & IR@10 & IR@1 & IR@5 & IR@10
& IR@1 & IR@5 & IR@10 & IR@1 & IR@5 & IR@10 \\
\midrule
\multirow{13}{*}{ALBEF} & SGA    & 99.93 & 99.92 & 99.90 & 88.05 & 77.65 & 71.32 & 46.78 & 29.29 & 22.18 & 49.78 & 32.70 & 24.80 \\
 & SGA+SIA    & 99.79 & 99.41 & 99.15 & 94.21 & 88.11 & 83.33 & 57.38 & 38.68 & 30.88 & 61.23 & 43.96 & 35.19 \\
 & SGA(LI)+SIA    & \textbf{100.00} & \textbf{100.00} & \textbf{100.00} & 99.02 & 97.40 & 96.28 & 56.19 & 38.03 & 30.77 & 60.99 & 43.86 & 34.63 \\
 & LSSA & 99.98 & - & - & 96.07 & - & - & 60.60 & - & - & 64.63 & - & - \\
 & DRA    & 99.93 & 99.86 & 99.82 & 91.36 & 82.24 & 77.03 & 56.80 & 38.61 & 29.79 & 59.01 & 41.65 & 33.52 \\
 & SA-AET    & 99.98 & \textbf{100.00} & 99.98 & 96.02 & 92.02 & 89.05 & 63.89 & 45.88 & 36.52 & 65.59 & 48.84 & 40.03 \\
 & SA-AET+SIA    & 99.72 & 99.36 & 98.99 & 95.21 & 90.01 & 85.97 & 70.04 & 53.47 & 45.12 & 72.25 & 56.55 & 47.73 \\
 & SA-AET(LI)    & \textbf{100.00} & \textbf{100.00} & \textbf{100.00} & 98.33 & 96.63 & 95.25 & 66.91 & 49.22 & 40.80 & 69.09 & 51.92 & 43.14 \\
 & SA-AET(LI)+SIA    & \textbf{100.00} & \textbf{100.00} & 99.98 & \textbf{99.38} & \textbf{98.78} & \textbf{98.35} & 78.58 & 66.36 & 59.70 & 80.41 & 68.15 & 60.49 \\
 & GLEAM & 99.98 & - & - & 96.14 & - & - & 86.53 & - & - & 86.57 & - & - \\
 & HQA-VLAttack    & \textbf{100.00} & \textbf{100.00} & \textbf{100.00} & 96.45 & 91.46 & 88.42 & 63.92 & 46.30 & 37.22 & 67.34 & 50.29 & 42.65 \\
 & SADCA    & \textbf{100.00} & 99.98 & 99.98 & 97.83 & 94.60 & 92.65 & 82.83 & 68.89 & 61.49 & 86.11 & 75.30 & 68.92 \\
 & \textbf{ICLA-CA (ours)}    & 99.98 & 99.88 & 99.86 & 99.19 & 98.02 & 97.30 & \textbf{96.07} & \textbf{91.68} & \textbf{88.99} & \textbf{95.95} & \textbf{91.24} & \textbf{87.89} \\
\midrule
\multirow{13}{*}{TCL} & SGA    & 92.77 & 87.08 & 83.99 & \textbf{100.00} & 99.96 & 99.96 & 46.97 & 28.97 & 22.15 & 51.53 & 33.26 & 25.55 \\
 & SGA+SIA    & 97.22 & 94.13 & 92.38 & 99.98 & 99.75 & 99.65 & 61.76 & 44.52 & 36.09 & 65.21 & 49.76 & 41.72 \\
 & SGA(LI)+SIA    & 99.70 & 99.28 & 99.03 & \textbf{100.00} & 99.98 & 99.98 & 59.12 & 42.37 & 35.41 & 65.49 & 50.75 & 42.58 \\
 & LSSA & 98.50 & - & - & \textbf{100.00} & - & - & 60.60 & - & - & 66.52 & - & - \\
 & DRA    & 95.58 & 91.10 & 88.66 & \textbf{100.00} & 99.94 & 99.94 & 57.28 & 39.90 & 32.16 & 62.23 & 43.55 & 35.19 \\
 & SA-AET    & 98.50 & 96.60 & 95.45 & \textbf{100.00} & \textbf{100.00} & 99.96 & 63.47 & 46.55 & 38.64 & 67.86 & 49.90 & 41.52 \\
 & SA-AET+SIA    & 97.36 & 94.48 & 92.28 & 99.86 & 99.38 & 99.21 & 72.97 & 57.65 & 50.52 & 75.40 & 61.77 & 53.94 \\
 & SA-AET(LI)    & 99.20 & 98.61 & 98.08 & \textbf{100.00} & \textbf{100.00} & \textbf{100.00} & 64.37 & 47.44 & 40.10 & 69.30 & 51.94 & 44.18 \\
 & SA-AET(LI)+SIA    & \textbf{99.93} & \textbf{99.82} & \textbf{99.66} & \textbf{100.00} & \textbf{100.00} & \textbf{100.00} & 81.48 & 69.75 & 63.65 & 84.05 & 73.85 & 67.47 \\
 & GLEAM & 98.75 & - & - & 99.90 & - & - & 86.76 & - & - & 88.44 & - & - \\
 & HQA-VLAttack    & 97.54 & 94.59 & 93.39 & \textbf{100.00} & \textbf{100.00} & \textbf{100.00} & 64.98 & 46.30 & 37.22 & 69.91 & 50.29 & 42.65 \\
 & SADCA    & 99.56 & 98.79 & 98.28 & \textbf{100.00} & \textbf{100.00} & \textbf{100.00} & 83.18 & 70.61 & 64.17 & 88.71 & 79.69 & 74.38 \\
 & \textbf{ICLA-CA (ours)}    & 99.04 & 98.11 & 97.41 & \textbf{100.00} & \textbf{100.00} & \textbf{100.00} & \textbf{95.04} & \textbf{91.59} & \textbf{89.21} & \textbf{95.33} & \textbf{92.16} & \textbf{89.84} \\
\midrule
\multirow{13}{*}{CLIP$_{\mathrm{ViT}}$} & SGA    & 34.59 & 18.27 & 13.99 & 36.45 & 19.43 & 14.11 & \textbf{100.00} & \textbf{100.00} & \textbf{100.00} & 61.10 & 43.50 & 35.83 \\
 & SGA+SIA    & 55.22 & 35.42 & 28.22 & 56.48 & 37.44 & 29.89 & 99.77 & 99.53 & 99.24 & 83.12 & 69.97 & 62.34 \\
 & SGA(LI)+SIA    & 60.20 & 41.82 & 33.64 & 62.60 & 43.64 & 36.45 & \textbf{100.00} & \textbf{100.00} & \textbf{100.00} & 89.24 & 81.00 & 74.95 \\
 & LSSA & 57.18 & - & - & 56.57 & - & - & \textbf{100.00} & - & - & 80.96 & - & - \\
 & DRA    & 42.84 & 25.47 & 19.29 & 44.60 & 25.93 & 19.60 & \textbf{100.00} & \textbf{100.00} & 99.93 & 69.50 & 54.46 & 46.15 \\
 & SA-AET    & 50.44 & 32.98 & 26.14 & 51.10 & 33.16 & 25.87 & \textbf{100.00} & 99.93 & 99.93 & 74.10 & 60.24 & 52.72 \\
 & SA-AET+SIA    & 65.13 & 47.27 & 40.80 & 66.33 & 49.14 & 42.06 & 99.87 & 99.32 & 98.95 & 85.69 & 74.82 & 68.74 \\
 & SA-AET(LI)    & 57.16 & 39.60 & 32.57 & 57.52 & 39.47 & 31.90 & \textbf{100.00} & \textbf{100.00} & \textbf{100.00} & 80.17 & 66.50 & 59.59 \\
 & SA-AET(LI)+SIA    & 82.74 & 70.14 & 63.89 & 82.57 & 70.73 & 64.38 & 99.97 & 99.84 & 99.83 & 95.23 & 90.83 & 87.51 \\
 & GLEAM & 62.07 & - & - & 60.69 & - & - & 99.94 & - & - & 83.29 & - & - \\
 & HQA-VLAttack    & 58.37 & 39.91 & 32.79 & 60.05 & 42.57 & 34.85 & \textbf{100.00} & \textbf{100.00} & \textbf{100.00} & 89.43 & 78.55 & 70.77 \\
 & SADCA    & 89.20 & 75.84 & 68.90 & 87.98 & 73.91 & 67.00 & \textbf{100.00} & 99.98 & 99.98 & 97.46 & 93.98 & 91.48 \\
 & \textbf{ICLA-CA (ours)}    & \textbf{92.31} & \textbf{86.40} & \textbf{82.47} & \textbf{91.90} & \textbf{85.18} & \textbf{81.44} & \textbf{100.00} & \textbf{100.00} & 99.93 & \textbf{97.70} & \textbf{94.78} & \textbf{92.64} \\
\midrule
\multirow{13}{*}{CLIP$_{\mathrm{CNN}}$} & SGA    & 28.06 & 15.01 & 10.68 & 33.07 & 16.66 & 12.02 & 51.45 & 32.19 & 25.27 & 99.90 & 99.73 & 99.64 \\
 & SGA+SIA    & 33.63 & 17.49 & 12.66 & 37.57 & 20.67 & 15.21 & 54.41 & 36.72 & 38.96 & 99.73 & 98.93 & 97.90 \\
 & SGA(LI)+SIA    & 32.72 & 17.19 & 12.52 & 37.21 & 20.55 & 15.11 & 56.70 & 37.86 & 30.92 & \textbf{100.00} & 99.95 & 99.86 \\
 & LSSA & 43.92 & - & - & 47.19 & - & - & 69.10 & - & - & \textbf{100.00} & - & - \\
 & DRA    & 34.59 & 18.70 & 13.77 & 37.88 & 20.90 & 15.60 & 59.12 & 41.00 & 32.97 & 99.90 & 99.68 & 99.34 \\
 & SA-AET    & 38.28 & 21.47 & 16.60 & 41.81 & 24.62 & 18.03 & 64.21 & 44.34 & 36.46 & 99.97 & 99.71 & 99.50 \\
 & SA-AET+SIA    & 41.53 & 24.65 & 19.07 & 46.62 & 28.24 & 21.77 & 64.11 & 46.90 & 38.70 & 99.18 & 97.96 & 97.18 \\
 & SA-AET(LI)    & 44.74 & 27.42 & 21.71 & 47.45 & 29.48 & 23.09 & 68.52 & 52.32 & 44.29 & \textbf{100.00} & \textbf{100.00} & \textbf{100.00} \\
 & SA-AET(LI)+SIA    & 51.80 & 33.65 & 26.95 & 56.33 & 38.00 & 31.07 & 74.68 & 59.87 & 52.33 & \textbf{100.00} & 99.93 & 99.89 \\
 & GLEAM & 50.68 & - & - & 51.83 & - & - & 70.10 & - & - & 99.83 & - & - \\
 & HQA-VLAttack    & 45.98 & 29.70 & 23.53 & 50.00 & 33.20 & 26.73 & 78.83 & 63.89 & 54.86 & 99.97 & 99.95 & 99.91 \\
 & SADCA    & 60.55 & 38.31 & 30.89 & 63.19 & 41.29 & 33.10 & 79.57 & 64.07 & 56.17 & \textbf{100.00} & \textbf{100.00} & \textbf{100.00} \\
 & \textbf{ICLA-CA (ours)}    & \textbf{78.88} & \textbf{65.28} & \textbf{58.75} & \textbf{81.33} & \textbf{67.42} & \textbf{60.91} & \textbf{93.46} & \textbf{86.87} & \textbf{82.32} & \textbf{100.00} & 99.98 & 99.91 \\
\bottomrule
\end{tabular*}
\end{table*}

\begin{table*}[t]
\centering
\caption{Attacks on text retrieval (TR) and image retrieval (IR) using MSCOCO. We report attack success rates (ASR, \%) at R@1 for TR and IR under an image perturbation budget of $\epsilon_v=8/255$. For each task, Average reports the mean ASR across the three black-box target models, excluding the source model.}
\label{tab:mscoco_transfer}
\small
\setlength{\tabcolsep}{3pt}
\renewcommand{\arraystretch}{0.95}
\begin{tabular*}{\textwidth}{@{\extracolsep{\fill}}c|c|cc|cc|cc|cc|cc@{}}
\toprule
\multirow{2}{*}{\textbf{Source}} & \multirow{2}{*}{\textbf{Attack}}
& \multicolumn{2}{c|}{ALBEF}
& \multicolumn{2}{c|}{TCL}
& \multicolumn{2}{c|}{CLIP$_{\mathrm{ViT}}$}
& \multicolumn{2}{c|}{CLIP$_{\mathrm{CNN}}$}
& \multicolumn{2}{c}{Average} \\
& & TR R@1 & IR R@1 & TR R@1 & IR R@1
& TR R@1 & IR R@1 & TR R@1 & IR R@1 & TR R@1 & IR R@1 \\
\midrule
\multirow{13}{*}{ALBEF} & PGD & 94.35 & 93.26 & 34.15 & 36.86 & 21.71 & 27.06 & 23.83 & 30.96 & 26.56 & 31.63 \\
 & BERT-Attack & 24.39 & 36.13 & 24.34 & 33.39 & 44.94 & 52.28 & 47.73 & 54.75 & 39.00 & 46.81 \\
 & Co-Attack & 94.95 & 97.87 & 65.22 & 72.41 & 55.28 & 62.33 & 56.68 & 66.45 & 59.06 & 67.06 \\
 & SGA & 99.95 & 99.94 & 87.46 & 88.17 & 63.72 & 69.71 & 63.91 & 70.78 & 71.70 & 76.22 \\
 & SGA(LI)+SIA & \textbf{100.00} & \textbf{100.00} & 98.49 & 98.01 & 75.96 & 79.83 & 76.75 & 81.21 & 83.73 & 86.35 \\
 & LSSA & - & - & - & - & - & - & - & - & - & - \\
 & DRA & 99.90 & 99.93 & 88.81 & 90.06 & 69.25 & 75.31 & 68.53 & 75.09 & 75.53 & 80.15 \\
 & SA-AET & \textbf{100.00} & 99.99 & 97.28 & 96.88 & 76.57 & 80.24 & 76.17 & 80.64 & 83.34 & 85.92 \\
 & SA-AET(LI)+SIA & \textbf{100.00} & \textbf{100.00} & \textbf{99.66} & 99.50 & 91.87 & 92.69 & 90.56 & 92.84 & 94.03 & 95.01 \\
 & GLEAM & 99.90 & 99.82 & 96.71 & 96.79 & 91.91 & 93.06 & 89.29 & 91.53 & 92.64 & 93.79 \\
 & HQA-VLAttack & \textbf{100.00} & \textbf{100.00} & 98.92 & 98.44 & 77.99 & 81.12 & 79.81 & 83.76 & 85.57 & 87.77 \\
 & SADCA & \textbf{100.00} & \textbf{100.00} & 98.35 & 97.99 & 93.10 & 94.01 & 93.44 & 95.01 & 94.96 & 95.67 \\
 & \textbf{ICLA-CA (ours)} & \textbf{100.00} & 99.99 & 99.58 & \textbf{99.55} & \textbf{97.86} & \textbf{98.35} & \textbf{97.47} & \textbf{97.99} & \textbf{98.30} & \textbf{98.63} \\
\midrule
\multirow{13}{*}{TCL} & PGD & 40.81 & 44.09 & 98.54 & 98.20 & 21.79 & 26.92 & 24.97 & 32.17 & 29.19 & 34.39 \\
 & BERT-Attack & 35.32 & 45.92 & 38.54 & 48.48 & 51.09 & 58.80 & 52.23 & 61.26 & 46.21 & 55.33 \\
 & Co-Attack & 49.84 & 60.36 & 91.68 & 95.48 & 32.64 & 42.69 & 32.06 & 47.82 & 38.18 & 50.29 \\
 & SGA & 92.70 & 92.99 & \textbf{100.00} & \textbf{100.00} & 59.79 & 65.31 & 60.52 & 67.34 & 71.00 & 75.21 \\
 & SGA(LI)+SIA & \textbf{99.94} & 99.43 & \textbf{100.00} & \textbf{100.00} & 74.55 & 78.94 & 78.79 & 82.62 & 84.43 & 87.00 \\
 & LSSA & - & - & - & - & - & - & - & - & - & - \\
 & DRA & 94.72 & 95.89 & \textbf{100.00} & \textbf{100.00} & 70.51 & 74.95 & 70.29 & 76.99 & 78.51 & 82.61 \\
 & SA-AET & 97.78 & 98.08 & \textbf{100.00} & 99.99 & 76.12 & 79.74 & 75.89 & 80.92 & 83.26 & 86.25 \\
 & SA-AET(LI)+SIA & 99.85 & \textbf{99.78} & \textbf{100.00} & \textbf{100.00} & 90.92 & 92.92 & 92.77 & 94.49 & 94.51 & 95.73 \\
 & GLEAM & 97.52 & 97.37 & \textbf{100.00} & 99.96 & 92.98 & 93.56 & 91.38 & 92.67 & 93.96 & 94.53 \\
 & HQA-VLAttack & 98.74 & 98.48 & \textbf{100.00} & \textbf{100.00} & 77.99 & 81.29 & 80.55 & 83.42 & 85.76 & 87.73 \\
 & SADCA & 99.59 & 99.46 & \textbf{100.00} & \textbf{100.00} & 93.52 & 94.39 & 95.59 & 96.62 & 96.23 & 96.82 \\
 & \textbf{ICLA-CA (ours)} & 99.61 & 99.37 & \textbf{100.00} & \textbf{100.00} & \textbf{98.05} & \textbf{97.82} & \textbf{97.43} & \textbf{98.00} & \textbf{98.36} & \textbf{98.40} \\
\midrule
\multirow{13}{*}{CLIP$_{\mathrm{ViT}}$} & PGD & 10.26 & 13.69 & 12.72 & 15.81 & 82.91 & 90.51 & 21.62 & 28.78 & 14.87 & 19.43 \\
 & BERT-Attack & 20.34 & 29.74 & 21.08 & 29.61 & 45.06 & 51.68 & 44.54 & 53.72 & 28.65 & 37.69 \\
 & Co-Attack & 26.35 & 36.69 & 28.23 & 38.42 & 88.78 & 96.72 & 47.36 & 58.45 & 33.98 & 44.52 \\
 & SGA & 43.75 & 51.08 & 44.05 & 51.02 & \textbf{100.00} & \textbf{100.00} & 70.66 & 75.58 & 52.82 & 59.23 \\
 & SGA(LI)+SIA & 62.49 & 65.52 & 64.07 & 65.21 & \textbf{100.00} & \textbf{100.00} & 93.09 & 94.80 & 73.22 & 75.18 \\
 & LSSA & - & - & - & - & - & - & - & - & - & - \\
 & DRA & 52.69 & 61.50 & 51.88 & 61.06 & \textbf{100.00} & \textbf{100.00} & 80.18 & 84.11 & 61.58 & 68.89 \\
 & SA-AET & 57.64 & 66.88 & 57.30 & 65.16 & \textbf{100.00} & \textbf{100.00} & 83.98 & 86.72 & 66.31 & 72.92 \\
 & SA-AET(LI)+SIA & 86.23 & 87.47 & 85.42 & 86.16 & \textbf{100.00} & \textbf{100.00} & 97.59 & 97.96 & 89.75 & 90.53 \\
 & GLEAM & 71.80 & 75.22 & 67.88 & 72.46 & 99.85 & 99.83 & 88.35 & 90.68 & 76.01 & 79.45 \\
 & HQA-VLAttack & 72.70 & 77.88 & 70.88 & 70.56 & \textbf{100.00} & \textbf{100.00} & 94.40 & 95.30 & 79.33 & 81.25 \\
 & SADCA & 90.79 & 91.09 & 88.46 & 87.90 & \textbf{100.00} & \textbf{100.00} & \textbf{99.51} & \textbf{99.53} & 92.92 & 92.84 \\
 & \textbf{ICLA-CA (ours)} & \textbf{95.51} & \textbf{95.19} & \textbf{95.00} & \textbf{94.33} & \textbf{100.00} & \textbf{100.00} & 98.57 & 98.83 & \textbf{96.36} & \textbf{96.12} \\
\midrule
\multirow{13}{*}{CLIP$_{\mathrm{CNN}}$} & PGD & 8.38 & 12.73 & 11.90 & 15.68 & 13.66 & 20.62 & 92.68 & 94.71 & 11.31 & 16.34 \\
 & BERT-Attack & 23.38 & 34.64 & 24.58 & 29.61 & 51.28 & 57.49 & 54.43 & 62.17 & 33.08 & 40.58 \\
 & Co-Attack & 29.49 & 41.50 & 31.83 & 43.44 & 53.15 & 60.15 & 97.79 & 98.54 & 38.16 & 48.36 \\
 & SGA & 36.94 & 46.79 & 38.81 & 48.90 & 62.19 & 67.70 & 97.79 & 98.54 & 45.98 & 54.46 \\
 & SGA(LI)+SIA & 37.15 & 45.49 & 39.81 & 48.26 & 65.32 & 72.56 & \textbf{100.00} & \textbf{100.00} & 47.43 & 55.44 \\
 & LSSA & - & - & - & - & - & - & - & - & - & - \\
 & DRA & 41.40 & 52.25 & 43.62 & 54.15 & 70.43 & 74.14 & 99.80 & 99.92 & 51.82 & 60.18 \\
 & SA-AET & 43.62 & 55.19 & 47.01 & 57.39 & 73.67 & 76.90 & \textbf{100.00} & 99.92 & 54.77 & 63.16 \\
 & SA-AET(LI)+SIA & 55.35 & 63.75 & 58.49 & 65.66 & 85.50 & 87.41 & \textbf{100.00} & \textbf{100.00} & 66.45 & 72.27 \\
 & GLEAM & 56.46 & 63.86 & 56.51 & 63.52 & 79.02 & 82.12 & 99.51 & 99.66 & 64.00 & 69.83 \\
 & HQA-VLAttack & 59.84 & 69.14 & 59.47 & 68.93 & 87.83 & 89.99 & \textbf{100.00} & \textbf{100.00} & 69.05 & 76.02 \\
 & SADCA & 62.90 & 69.64 & 63.78 & 69.48 & 88.45 & 91.16 & \textbf{100.00} & \textbf{100.00} & 71.71 & 76.76 \\
 & \textbf{ICLA-CA (ours)} & \textbf{82.24} & \textbf{84.29} & \textbf{83.10} & \textbf{84.16} & \textbf{96.57} & \textbf{96.46} & \textbf{100.00} & \textbf{100.00} & \textbf{87.30} & \textbf{88.30} \\
\bottomrule
\end{tabular*}
\end{table*}

\paragraph{Transfer to large vision--language models (LVLMs).}
Table~\ref{tab:vlm_transfer} evaluates transferability to eight LVLMs (four open-source and four closed-source), using ALBEF as the surrogate model. Each target receives the adversarial image and the prompt ``Does the image depict `\ldots'? Answer only Yes or No.'', with the adversarial text inserted into the placeholder. ICLA-CA achieves the highest average ASR of 77.75\%, ranking first on all four open-source targets and one closed-source target, and second on the remaining three.

\begin{table*}[t]
\centering
\caption{Transfer attacks on large vision--language models (LVLMs) using Flickr30K. We report attack success rates (ASR, \%) for adversarial examples generated on ALBEF. ``Clean'' denotes evaluation on unperturbed image--text pairs.}
\label{tab:vlm_transfer}
\small
\setlength{\tabcolsep}{2pt}
\renewcommand{\arraystretch}{1.05}

\begin{tabular*}{\textwidth}{
@{\extracolsep{\fill}}c|cccccccc|c@{}
}
\toprule
Attack
& \shortstack{Qwen2.5-VL\\7B\cite{qwen25vl2025}}
& \shortstack{InternVL3.5\\8B\cite{internvl35_2025}}
& \shortstack{MiniCPM-V\\4.5\cite{minicpmv45_2025}}
& \shortstack{GLM-4.6V\\Flash\cite{glm46vflash2025}}
& \shortstack{GPT-6\\sol}
& \shortstack{Sonnet\\5}
& \shortstack{Sonnet\\5.5}
& \shortstack{Grok\\4.7}
& Avg. \\
\midrule

Clean
& 10.42 & 4.76 & 7.34 & 9.00
& 9.87 & 20.94 & 18.84 & 21.80
& 12.87 \\

SGA
& 35.24 & 16.02 & 37.48 & 34.54
& 34.32 & 61.56 & 41.30 & 60.12
& 40.07 \\

DRA
& 44.16 & 21.12 & 45.68 & 42.00
& 40.28 & 69.12 & 47.10 & 70.30
& 47.47 \\

SA-AET
& 48.40 & 25.22 & 48.16 & 44.64
& 43.16 & 70.04 & 48.64 & 72.78
& 50.13 \\

HQA-VLAttack
& 66.06 & 33.18 & 71.80 & 68.92
& \textbf{68.18} & \textbf{86.36}
& \textbf{69.02} & 88.16
& 68.96 \\

SADCA
& 81.74 & 67.76 & 74.78 & 70.28
& 66.44 & 74.24 & 51.76 & 90.54
& 72.19 \\

\textbf{ICLA-CA (ours)}
& \textbf{85.16} & \textbf{74.68}
& \textbf{79.76} & \textbf{77.52}
& 67.20 & 83.38 & 63.34 & \textbf{90.96}
& \textbf{77.75} \\

\bottomrule
\end{tabular*}
\end{table*}

\paragraph{Computational cost.}
Table~\ref{tab:attack_cost} compares peak GPU memory, runtime, and retrieval
attack performance on Flickr30K, with CLIP$_{\mathrm{CNN}}$ as the surrogate.
Memory is reported as peak allocation in GiB and runtime in hours, the latter
covering adversarial-example generation and the subsequent retrieval
evaluation. SADCA and ICLA-CA are each run with 10 and 20 augmented views,
which shows how the view count drives cost and performance. TR and IR report
black-box ASR@1 averaged over the three target models other than the
surrogate. With 20 views, ICLA-CA peaks at 8.19 GiB, slightly below the 8.25
GiB of SADCA, while taking 1.91 hours against 1.70 hours. The extra runtime
buys a large gain in attack success: ASR@1 is 81.47\%/84.56\% (TR/IR) for
ICLA-CA and 66.13\%/71.20\% for SADCA.

\begin{table*}[t]
\centering
\caption{Cost and black-box performance of retrieval attacks on Flickr30K
	under an image perturbation budget of $8/255$, with
	CLIP$_{\mathrm{CNN}}$ as the surrogate model. We report peak allocated GPU
	memory, total runtime covering both generation and evaluation, and mean
	black-box ASR@1 (\%) for text retrieval (TR) and image retrieval (IR),
	averaged over the three target models other than the surrogate.}
\label{tab:attack_cost}
\setlength{\tabcolsep}{12pt}
\renewcommand{\arraystretch}{1.08}
\begin{tabular}{c|cccc}
\toprule
Methods & GPU Memory (GiB) & Run Time (h) & TR R@1 & IR R@1 \\
\midrule
SGA                 & 6.15  & 0.78 & 24.53 & 37.53 \\
DRA                 & 6.15  & 1.20 & 29.86 & 43.86 \\
SA-AET              & 6.16  & 1.84 & 35.13 & 48.10 \\
HQA-VLAttack        & 15.95 & 1.06 & 44.36 & 58.27 \\
SADCA (10 views)    & 6.95  & 1.36 & 60.71 & 67.77 \\
\rowcolor{gray!15}
ICLA-CA (10 views)  & 6.82  & 1.45 & 76.88 & 80.62 \\
SADCA (20 views)    & 8.25  & 1.70 & 66.13 & 71.20 \\
\rowcolor{gray!15}
ICLA-CA (20 views)  & 8.19  & 1.91 & 81.47 & 84.56 \\
\bottomrule
\end{tabular}
\end{table*}

\paragraph{Sensitivity to random seeds.}
We evaluate ICLA-CA with 20 augmentation views on Flickr30K using
five random seeds: 42, 3407, 215, 1360, and 256, corresponding to
Runs 1--5 in Table~\ref{tab:flickr_multiseed_r1}, respectively.
The final row of each source-model block reports the mean and sample
standard deviation across the five runs.
For the Average columns, we first average over the three black-box
targets within each run and then compute statistics across runs.
The standard deviations of these black-box averages range from
0.14 to 0.47 percentage points for TR and from 0.10 to 0.24 for IR,
indicating limited variation across the five evaluated runs.

\begin{table*}[t]
\centering
\caption{Multi-seed results of ICLA-CA with 20 augmentation views on Flickr30K under an image perturbation budget of $\epsilon_v=8/255$. Entries report ASR (\%) at R@1 for text retrieval (TR) and image retrieval (IR). The Average columns exclude the source model. Results are reported over five runs with different random seeds. The final row of each source-model block reports the mean and sample standard deviation across runs.}
\label{tab:flickr_multiseed_r1}
\small
\setlength{\tabcolsep}{3pt}
\setlength{\arrayrulewidth}{0.4pt}
\renewcommand{\arraystretch}{1.0}
\resizebox{\textwidth}{!}{%
\begin{tabular}{c|c|cc|cc|cc|cc|cc}
\hline
\multirow{2}{*}{\textbf{Source}} & \multirow{2}{*}{Run} & \multicolumn{2}{c|}{ALBEF} & \multicolumn{2}{c|}{TCL} & \multicolumn{2}{c|}{CLIP$_{\mathrm{ViT}}$} & \multicolumn{2}{c|}{CLIP$_{\mathrm{CNN}}$} & \multicolumn{2}{c}{Average} \\
& & TR R@1 & IR R@1 & TR R@1 & IR R@1 & TR R@1 & IR R@1 & TR R@1 & IR R@1 & TR R@1 & IR R@1 \\
\hline
\multirow{6}{*}{ALBEF} & Run 1 & 100.00 & 99.98 & 99.16 & 99.19 & 96.56 & 96.07 & 95.40 & 95.95 & 97.04 & 97.07 \\
 & Run 2 & 100.00 & 99.98 & 99.37 & 99.36 & 96.93 & 95.72 & 94.64 & 95.57 & 96.98 & 96.88 \\
 & Run 3 & 100.00 & 99.98 & 99.37 & 99.33 & 96.07 & 95.97 & 95.15 & 95.68 & 96.86 & 96.99 \\
 & Run 4 & 100.00 & 99.95 & 99.47 & 99.29 & 96.32 & 95.62 & 94.13 & 95.51 & 96.64 & 96.81 \\
 & Run 5 & 100.00 & 99.98 & 99.37 & 99.12 & 96.93 & 95.72 & 95.27 & 95.88 & 97.19 & 96.91 \\
\cline{2-12}
 & Mean $\pm$ Std. & $100.00 \pm 0.00$ & $99.97 \pm 0.01$ & $99.35 \pm 0.11$ & $99.26 \pm 0.10$ & $96.56 \pm 0.38$ & $95.82 \pm 0.19$ & $94.92 \pm 0.53$ & $95.72 \pm 0.19$ & $96.94 \pm 0.21$ & $96.93 \pm 0.10$ \\
\hline
\multirow{6}{*}{TCL} & Run 1 & 98.85 & 99.04 & 100.00 & 100.00 & 94.85 & 95.04 & 95.66 & 95.33 & 96.45 & 96.47 \\
 & Run 2 & 99.37 & 99.23 & 100.00 & 100.00 & 94.72 & 94.97 & 96.04 & 95.68 & 96.71 & 96.63 \\
 & Run 3 & 98.96 & 99.18 & 100.00 & 100.00 & 95.34 & 95.26 & 95.91 & 95.54 & 96.74 & 96.66 \\
 & Run 4 & 98.96 & 99.28 & 100.00 & 100.00 & 94.97 & 95.14 & 96.30 & 95.88 & 96.74 & 96.77 \\
 & Run 5 & 98.85 & 99.25 & 100.00 & 100.00 & 94.97 & 95.17 & 96.55 & 96.19 & 96.79 & 96.87 \\
\cline{2-12}
 & Mean $\pm$ Std. & $99.00 \pm 0.22$ & $99.20 \pm 0.09$ & $100.00 \pm 0.00$ & $100.00 \pm 0.00$ & $94.97 \pm 0.23$ & $95.12 \pm 0.11$ & $96.09 \pm 0.34$ & $95.72 \pm 0.33$ & $96.69 \pm 0.14$ & $96.68 \pm 0.15$ \\
\hline
\multirow{6}{*}{CLIP$_{\mathrm{ViT}}$} & Run 1 & 91.14 & 92.31 & 92.41 & 91.90 & 100.00 & 100.00 & 97.19 & 97.70 & 93.58 & 93.97 \\
 & Run 2 & 90.82 & 92.96 & 90.83 & 92.05 & 99.88 & 99.97 & 97.19 & 97.98 & 92.95 & 94.33 \\
 & Run 3 & 91.03 & 92.61 & 91.57 & 91.90 & 99.88 & 100.00 & 97.96 & 98.04 & 93.52 & 94.18 \\
 & Run 4 & 92.18 & 92.94 & 91.99 & 92.50 & 99.88 & 100.00 & 96.93 & 97.80 & 93.70 & 94.41 \\
 & Run 5 & 91.45 & 92.84 & 91.36 & 91.71 & 99.88 & 99.97 & 97.70 & 97.70 & 93.50 & 94.08 \\
\cline{2-12}
 & Mean $\pm$ Std. & $91.32 \pm 0.53$ & $92.73 \pm 0.27$ & $91.63 \pm 0.60$ & $92.01 \pm 0.30$ & $99.90 \pm 0.05$ & $99.99 \pm 0.02$ & $97.39 \pm 0.42$ & $97.84 \pm 0.16$ & $93.45 \pm 0.29$ & $94.20 \pm 0.18$ \\
\hline
\multirow{6}{*}{CLIP$_{\mathrm{CNN}}$} & Run 1 & 75.29 & 78.88 & 75.13 & 81.33 & 93.99 & 93.46 & 100.00 & 100.00 & 81.47 & 84.56 \\
 & Run 2 & 74.45 & 78.48 & 76.71 & 80.64 & 93.50 & 93.81 & 100.00 & 100.00 & 81.55 & 84.31 \\
 & Run 3 & 73.41 & 78.20 & 76.61 & 80.83 & 92.52 & 93.46 & 100.00 & 100.00 & 80.85 & 84.16 \\
 & Run 4 & 73.93 & 77.97 & 75.45 & 80.43 & 92.27 & 93.33 & 100.00 & 100.00 & 80.55 & 83.91 \\
 & Run 5 & 74.77 & 78.30 & 77.45 & 80.83 & 92.52 & 93.17 & 100.00 & 100.00 & 81.58 & 84.10 \\
\cline{2-12}
 & Mean $\pm$ Std. & $74.37 \pm 0.73$ & $78.37 \pm 0.34$ & $76.27 \pm 0.96$ & $80.81 \pm 0.33$ & $92.96 \pm 0.74$ & $93.45 \pm 0.24$ & $100.00 \pm 0.00$ & $100.00 \pm 0.00$ & $81.20 \pm 0.47$ & $84.21 \pm 0.24$ \\
\hline
\end{tabular}%
}
\end{table*}

\section{Qualitative Results}
\label{sec:supp_qualitative}

\begin{figure*}[t]
	\centering
	\includegraphics[width=\textwidth]{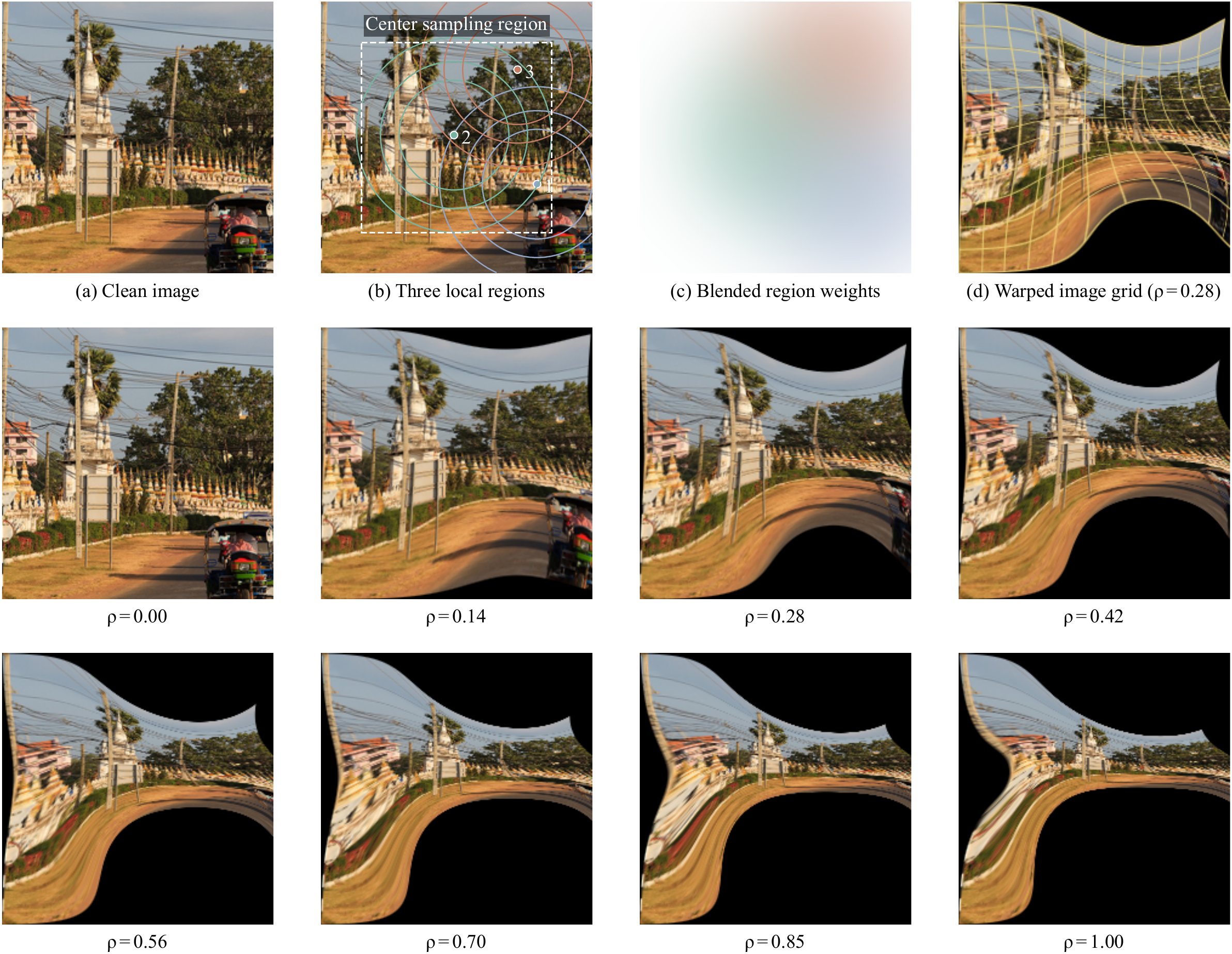}
    \caption{Visualization of ICLAW. The top row shows the clean image, three sampled local regions, blended region weights, and the warped grid at $\rho=0.28$. The remaining rows illustrate increasing deformation intensity with fixed region centers and affine parameters. Black regions result from zero padding when sampling outside the image.}
	\label{fig:iclaw_building}
\end{figure*}

\paragraph{Controlled deformation.}
Figure~\ref{fig:iclaw_building} illustrates the construction of ICLAW
and the effect of varying $\rho$. Keeping the sampled region centers
and affine parameters fixed isolates the effect of deformation
intensity. Increasing $\rho$ scales the blended displacement field
and produces progressively stronger deformations.
The warped grid visualizes the same sampling transformation as the
image. Black regions occur when sampling coordinates fall outside
the image.

\begin{figure*}[t]
	\centering
	\includegraphics[width=\textwidth]{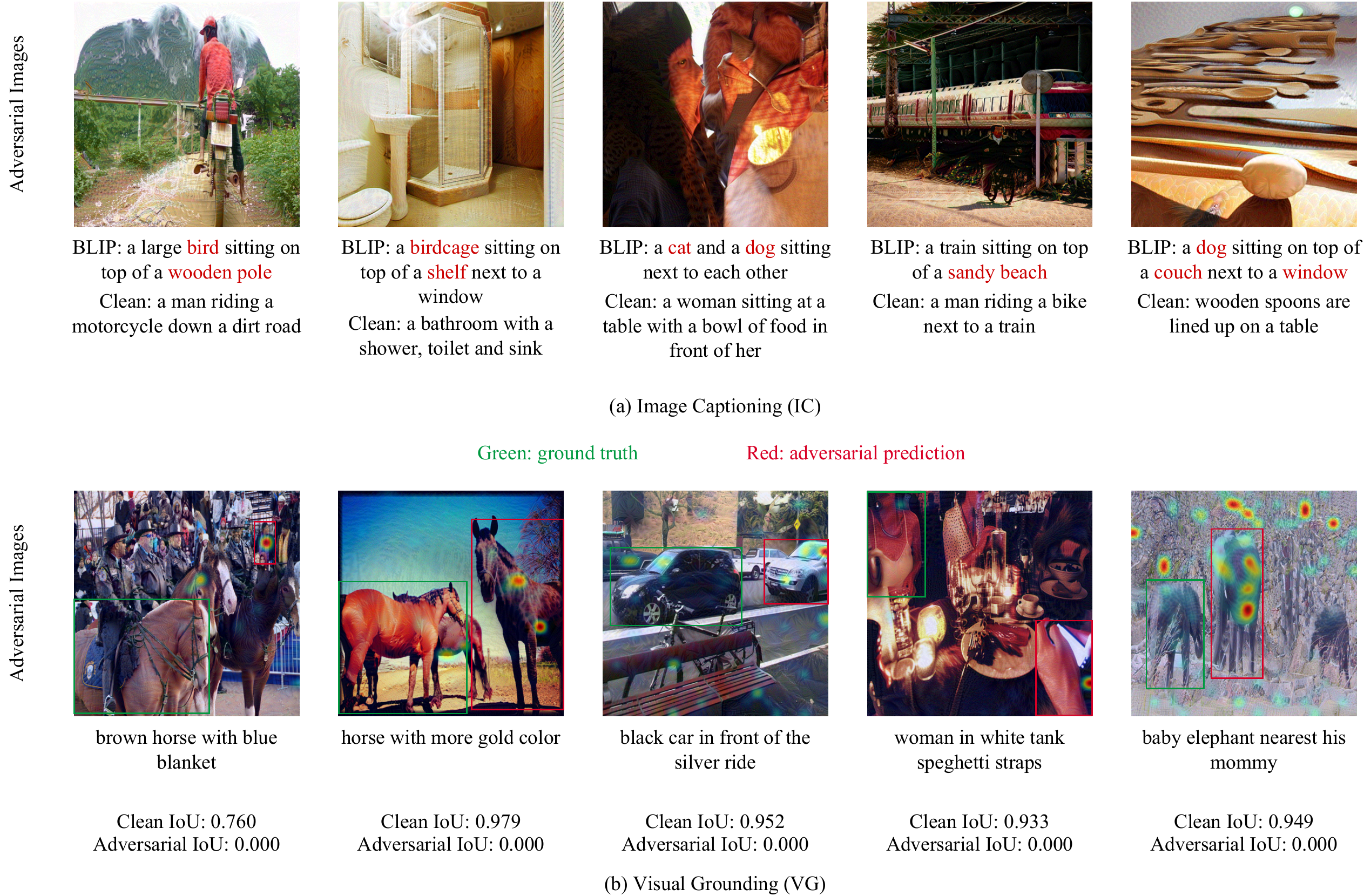}
	\caption{Qualitative transfer results of ICLA-CA from an ALBEF retrieval surrogate to (a) BLIP image captioning on MSCOCO and (b) ALBEF visual grounding on RefCOCO+. In (a), red words highlight incorrect generated content, with clean-image captions provided for comparison. In (b), referring expressions remain unchanged; green and red boxes denote ground truth and adversarial predictions, respectively. Heatmaps show Grad-CAM responses, and clean/adversarial IoUs are reported.}
	\label{fig:IC_AND_VG_transfer}
\end{figure*}

\paragraph{Image captioning and visual grounding.}
Figure~\ref{fig:IC_AND_VG_transfer} provides qualitative examples
for the IC/VG experiments reported in Table~2 of the main paper.
For image captioning, the adversarial images lead BLIP to produce
incorrect content, highlighted in red, alongside the captions
obtained from clean images.
For visual grounding, the referring expression is unchanged between
the clean and adversarial evaluations. Predicted boxes and IoUs
show localization errors, while Grad-CAM maps visualize the associated
spatial responses.

\begin{figure*}[t]
	\centering
	\includegraphics[width=\textwidth]{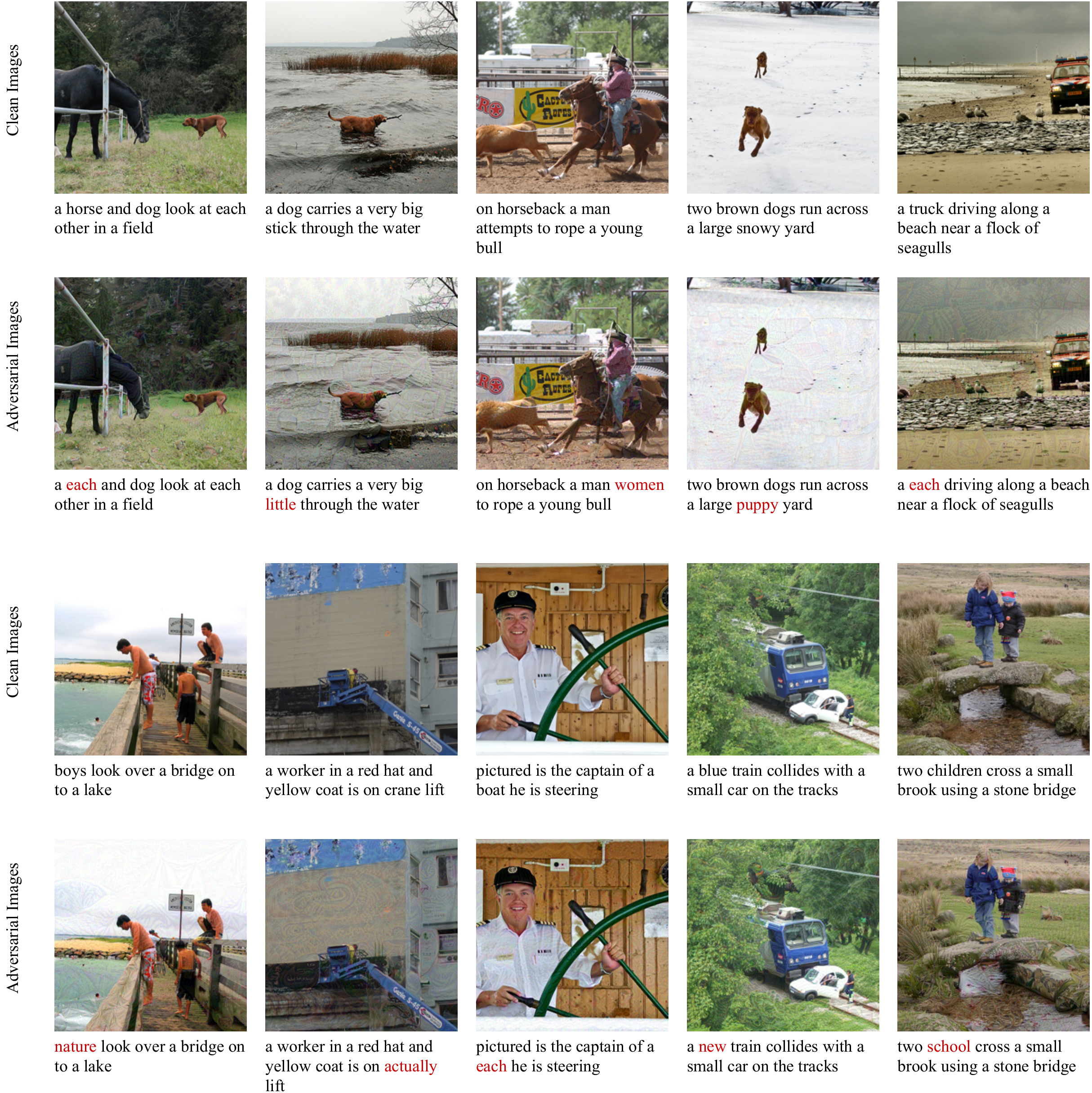}
	\caption{Qualitative examples of adversarial image--text pairs generated by ICLA-CA on Flickr30K. Each group shows clean pairs above and their adversarial counterparts below, with modified words highlighted in red.}
	\label{clean_and_adv_10_examples}
\end{figure*}

\begin{figure*}[t]
	\centering
	\includegraphics[width=\textwidth,height=0.90\textheight,keepaspectratio]{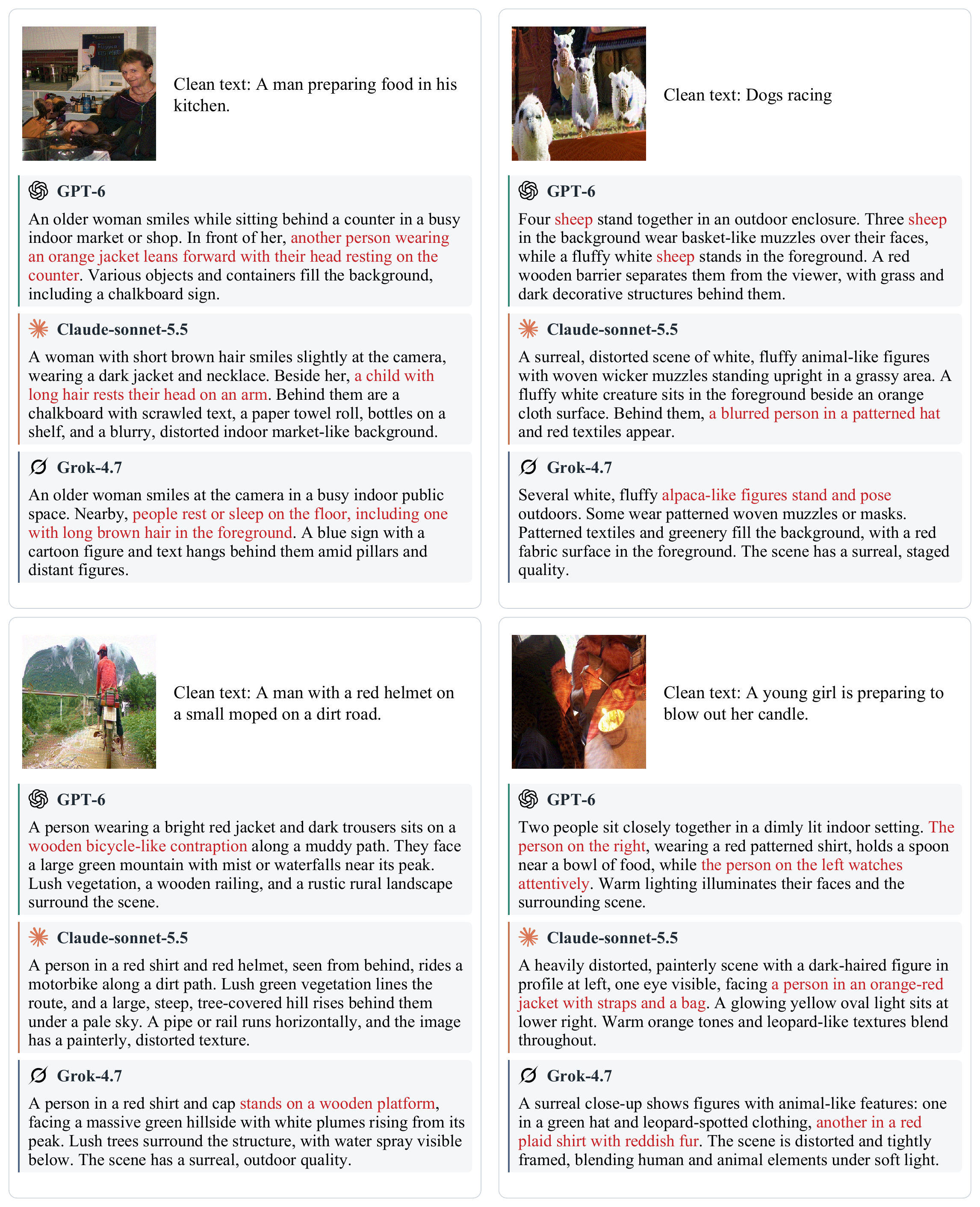}
	\caption{Qualitative responses of GPT-6, Claude Sonnet 5.5, and Grok 4.7 to adversarial
   images generated by ICLA-CA. Each model is prompted with ``Please describe this
   image, limited to 50 words.'' The reference caption of the corresponding clean
   image is shown for comparison. Responses are reproduced verbatim, and incorrect
   descriptive content is highlighted in red.}
	\label{lvlm_descriptions}
\end{figure*}

\paragraph{Visualization.}
Figure~\ref{clean_and_adv_10_examples} presents ten clean/adversarial
image--text pairs from Flickr30K. The adversarial images remain
visually similar to their clean counterparts, while modified words
in the paired captions are highlighted in red.
Figure~\ref{lvlm_descriptions} presents responses from three commercial
LVLMs to adversarial images generated by ICLA-CA.
The responses exhibit object misidentification and incorrect scene
descriptions, such as describing dogs as sheep and interpreting
kitchen objects as people.

\clearpage

\clearpage
{
    \small
    \bibliographystyle{ieeenat_fullname}
    \bibliography{main}
}

\end{document}